\documentclass[10pt]{article}

\usepackage[
  letterpaper,
  textwidth=6in,
  textheight=9in,
  centering
]{geometry}
\usepackage[utf8]{inputenc} %
\usepackage[T1]{fontenc}    %
\usepackage[english]{babel}
\usepackage{microtype}      %
\usepackage[parfill]{parskip}
\usepackage{xcolor}         %

\usepackage{natbib}
\setcitestyle{authoryear,round,citesep={;},aysep={,},yysep={,}}

\usepackage{amsmath,amssymb,amsfonts,mathtools}
\usepackage{bm,upgreek,dsfont}
\usepackage{nicefrac}
\usepackage{turnstile}
\usepackage{amsthm,thmtools,thm-restate}

\usepackage{graphics,graphicx}
\usepackage{tikz,tikz-cd}
\usepackage{pgfplots}
\pgfplotsset{compat=1.17}
\usepackage{float,placeins,wrapfig}
\usepackage{subcaption}
\usepackage{caption}    %
\usepackage{booktabs,array,multirow,makecell}
\usepackage{tabularx,longtable,tabu}
\usepackage{colortbl,tablefootnote}
\usepackage{arydshln}   %

\usepackage[shortlabels]{enumitem}  %
\usepackage{multicol,cuted}
\usepackage{changepage,ragged2e,stackengine}
\usepackage{titlesec,footmisc,footnote}
\usepackage{boxedminipage,tcolorbox}
\tcbuselibrary{skins}
\usepackage{relsize,xspace,xparse,ifthen}
\usepackage{appendix,breakcites}
\usepackage[normalem]{ulem}

\usepackage{listings}
\lstdefinestyle{py}{
  language=Python,
  basicstyle=\ttfamily\footnotesize,
  keywordstyle=\color{blue!60!black},
  commentstyle=\color{green!40!black}\itshape,
  stringstyle=\color{red!50!black},
  showstringspaces=false,
  columns=fullflexible,
  keepspaces=true,
  frame=single,
  framerule=0.3pt,
  aboveskip=4pt,
  belowskip=4pt,
}
\usepackage{algorithmic}
\usepackage[ruled,vlined]{algorithm2e}

\usepackage{pifont}     %
\usepackage{twemojis}

\usepackage{comment}    %
\usepackage{verbatim}
\usepackage{lipsum}

\newcommand{\adj}[1]{\bar{#1}}  %

\usepackage{siunitx}
\usepackage{amsmath,amsfonts,bm}

\def\eqref#1{equation~\ref{#1}}

\def\1{\bm{1}}

\DeclareMathAlphabet{\mathsfit}{\encodingdefault}{\sfdefault}{m}{sl}
\SetMathAlphabet{\mathsfit}{bold}{\encodingdefault}{\sfdefault}{bx}{n}

\DeclareMathOperator*{\argmin}{arg\,min}

\definecolor{rowblue}{HTML}{BD8DE1}  %
\newtcolorbox{asideleftbar}{enhanced,frame hidden,interior hidden,opacityback=0,boxrule=0pt,borderline west={1pt}{0pt}{black!60},left=7pt,top=0pt,bottom=0pt,boxsep=0pt}  %

\usepackage{url}            %
\usepackage{hyperref}
\hypersetup{
  colorlinks = true,          %
  linkcolor  = blue!60!black, %
  citecolor  = blue!60!black, %
  urlcolor   = blue!60!black, %
}
\usepackage{xurl}           %
\usepackage{cleveref}       %
\makeatletter
\renewcommand\hyper@natlinkbreak[2]{#1}
\makeatother

\title{\textbf{Hybrid Analytic Differentiability\\ for Physics Simulation}}

\author{
  Eliot Xing\footnotemark[1]\\
  Carnegie Mellon University\\
  \texttt{etaoxing@cmu.edu}
  \and
  Eric Heiden\\
  NVIDIA\\
  \texttt{eheiden@nvidia.com}
  \and
  Miles Macklin\\
  NVIDIA\\
  \texttt{mmacklin@nvidia.com}
}
\date{}

\begin{document}

\maketitle
{\renewcommand{\thefootnote}{\fnsymbol{footnote}}%
\footnotetext[1]{Work done during internship at NVIDIA.}}

\begin{abstract}
GPU-batched differentiable simulators usually obtain gradients through source-to-source auto-differentiation of the forward dynamics, implemented as operations in a tensor framework.
Obtaining stable gradients this way can require ad hoc smoothing and modifications of the dynamics, solver, or integrator, thereby altering the forward simulation.
In principle, MuJoCo's soft-contact and soft-constraint formulation reduces the constrained primal problem to unconstrained convex optimization over accelerations, for which the resulting dynamics are analytically differentiable.
In practice, however, MuJoCo XLA, which implements MuJoCo in the tensor framework JAX, differentiates its constraint solve in reverse mode by unrolling a fixed number of solver iterations.
This differentiates the path the solver took rather than the solution it reached, with memory cost that grows with the iteration count, and empirically requires further modification to obtain stable and useful gradients.
We introduce \emph{hybrid analytic differentiability}, which composes implicit differentiation, auto-differentiation, and custom analytic derivatives to compute gradients of the full MuJoCo simulation step.
Implicit differentiation of the converged solution takes one linear solve with the forward solver's own Hessian, at constant memory.
Autodiff covers the loop-free kernels and the replayed contact geometry, while custom analytic derivatives handle kinematic and inertial tree recursions, where autodiff misses.
Without modifying the forward dynamics in either code or formulation, we implement an efficient opt-in backward pass for MuJoCo Warp, a GPU-batched rewrite of MuJoCo in NVIDIA Warp, a framework that defines a kernel domain-specific language for physical simulation.
Our experiments demonstrate their use in initial value problems, trajectory optimization, and system identification.
\end{abstract}

\section{Introduction}
\label{sec:intro}

Gradients from differentiable simulation can efficiently optimize trajectories through contact, train control policies, and recover model parameters from data~\citep{belbuteperes2018endtoend,degrave2019differentiable}.
Backpropagation through time~\citep{werbos1990backpropagation, mozer1995focused} and analytic policy gradients enable first-order trajectory and policy optimization~\citep{freeman2021brax,xu2022shac,georgiev2024adaptive,xing2025stabilizing}, while system identification with simulation gradients can fit simulation parameters to observed motions~\citep{heiden2019interactive,jatavallabhula2021gradsim,chen2023realtime,ma2023learning}.
GPU-batched differentiable simulators usually obtain gradients through source-to-source auto-differentiation of the forward dynamics, implementing entire physics engines using tensor frameworks designed for neural networks~\citep{abadi2016tensorflow,paszke2019pytorch,bradbury2018jax}.
However, obtaining stable gradients this way can require ad hoc smoothing and modifications of the dynamics, solver, or integrator, which alter the forward simulation.
How can we compute useful simulation gradients at GPU scale without changing the forward simulation?

\begin{figure}[t]
  \centering
  \includegraphics[width=\linewidth]{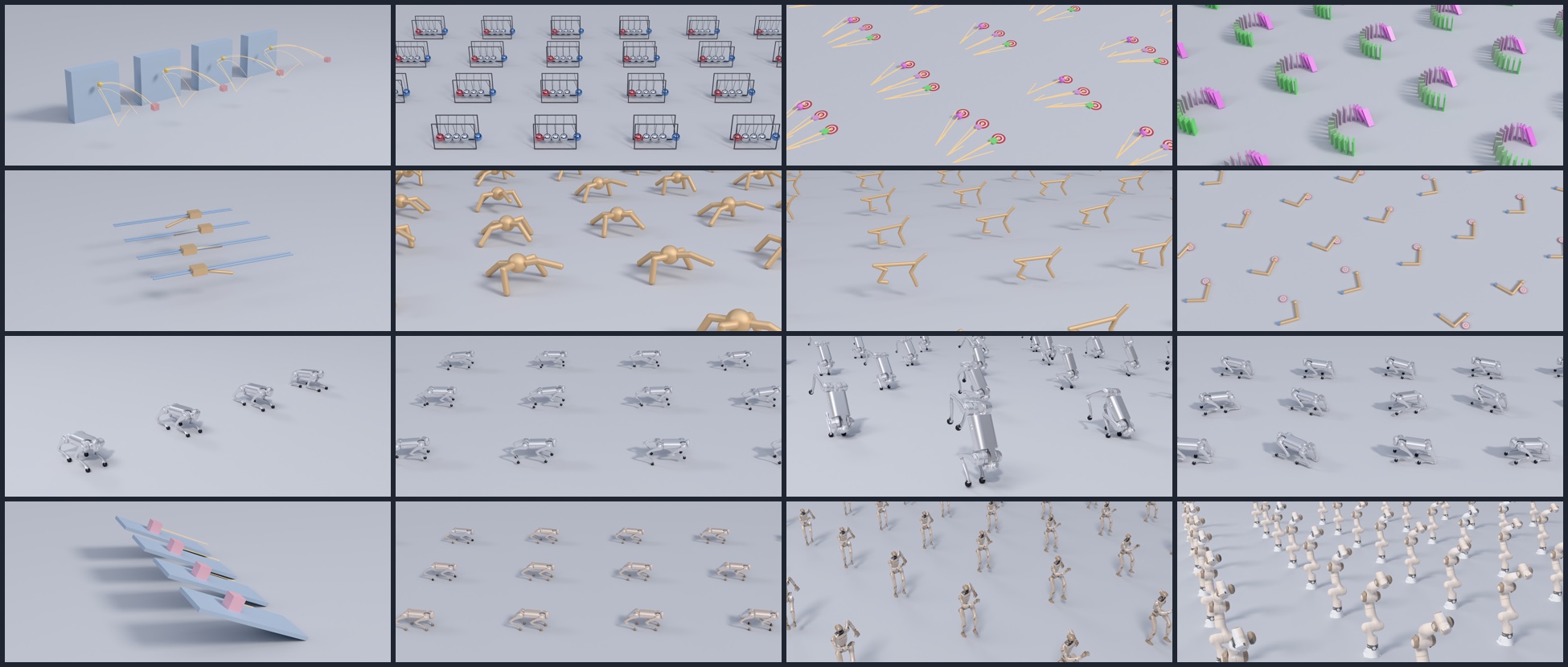}
  \caption{\textbf{Overview.} Visualization of tasks for Differentiable MuJoCo Warp, spanning initial value problems, trajectory optimization, and system identification.}
  \label{fig:overview}
\end{figure}

MuJoCo~\citep{todorov2012mujoco} is a popular physics engine built for model-based control, with a native C implementation that predates the modern autodiff era and provides only select analytic Jacobians.
To support trajectory optimization and model predictive control (MPC), MuJoCo's contact model was designed to be convex, smooth, and invertible~\citep{todorov2011convex}.
In principle, MuJoCo's soft-contact and soft-constraint formulation reduces the constrained primal problem to an unconstrained convex optimization problem over accelerations, for which the resulting dynamics are analytically differentiable.
In practice, typical implementations compute MuJoCo gradients using finite differences or auto-differentiation.
For example, MuJoCo MPC~\citep{howell2022} uses finite differences and MuJoCo XLA (MJX), implemented in the tensor framework JAX, unrolls a fixed number of solver iterations.
For MJX, this differentiates the solver's iteration path rather than the converged solution, with memory cost that grows with the iteration count, and empirically requires further modification to obtain stable, useful gradients~\citep{paulus2025diffmjx}.

Physics simulation requires executing algorithms, whereas tensor frameworks compose math operations.
Simulation code is branchy, geometric, sparse, and stateful.
Instead, kernel domain-specific languages (DSLs) shift differentiable computation from tensor algebra to an imperative programming model, enabling users to directly control operations within kernel programs.
DiffTaichi~\citep{hu2020difftaichi} and later NVIDIA Warp~\citep{warp} introduced high-performance Python-embedded kernel DSLs for physical simulation.
Each kernel's Python source is parsed into an abstract syntax tree (AST) and lowered to a static single-assignment (SSA) intermediate representation.
Once in SSA, reversing the program becomes mechanical.
Source-code transformation~\citep{griewank2008evaluating} produces each primal kernel and its adjoint, and just-in-time compilation turns them into executable code for CPUs or GPUs.
For backpropagation, a tape records an execution trace of kernel launches~\citep{wengert1964simple} and invokes the corresponding adjoint kernels in reverse order.
Modern machine learning frameworks also use GPU kernel DSLs for flexibility and performance~\citep{tillet2019triton,spector2024thunderkittens,cutile}.

While kernel DSLs give more control over the compute graph, just because gradients can be computed does not mean they are useful for optimization.
Contact, friction, joint limits, and long horizons can degrade the gradient signal.
Rewriting a physics engine in a tensor framework or kernel DSL is not enough.
Producing a ``production-ready'' differentiable simulation requires consideration of the programming framework, physical model, numerical solver, and optimization algorithm. We introduce \emph{hybrid analytic differentiability}, which composes implicit differentiation, auto-differentiation, and custom analytic derivatives, to compute gradients for the full MuJoCo simulation step.
\begin{itemize}
    \item[(i)] \emph{implicit differentiation} of the converged constraint solution, using the adjoint method for one linear solve with the forward solver's own Hessian, at constant memory.
    \item[(ii)] \emph{auto-differentiation} of loop-free kernels for force laws, integrator updates, and replayed contact geometry, with backward code generated directly from forward code.
    \item[(iii)] \emph{custom analytic derivatives} for kinematic and inertial tree recursions, where autodiff misses due to dynamic loops, in-place array assignments, or singular points.
    \end{itemize}
We implement an efficient opt-in backward pass for MuJoCo Warp, a GPU-batched rewrite of MuJoCo in the kernel domain-specific language NVIDIA Warp, without changing the forward dynamics in code or formulation.
Given cotangents of the next state, one CUDA-graphable backward pass computes gradients with respect to the previous state, control, and marked model parameters for all worlds in parallel.
The forward simulation remains bit-identical.
Gradients are exact with the contact set, constraint zones, and collision witnesses held fixed at the discrete choices the forward pass made.
We demonstrate their use in experiments spanning initial value problems, trajectory optimization, and system identification.

\section{Related Work}
\label{sec:related}

Most GPU-batched differentiable simulators compute gradients by auto-differentiation and unrolling the forward steps.
Brax~\citep{freeman2021brax} and MuJoCo XLA (MJX) express rigid-body dynamics in JAX, leveraging tensor frameworks.
Tiny Differentiable Simulator templates its C++ simulation code, allowing different autodiff libraries to propagate derivatives through its rigid-body dynamics~\citep{heiden2021neuralsim}.
DiffTaichi~\citep{hu2020difftaichi} and NVIDIA Warp~\citep{warp} introduce Python-embedded kernel DSLs for physical simulation that generate adjoint kernels through source-code transformation.
The precursor to Warp, dFlex~\citep{xu2022shac,jatavallabhula2021gradsim,heiden2023disect}, implemented multiphysics simulation in a kernel-based DSL, which provided interoperability with the tensor framework PyTorch.
Across both, differentiating an iterative solver by unrolling the forward program through its executed iterations requires retaining or recomputing intermediate states, with checkpointing trading off additional computation for reduced memory~\citep{qiao2021efficient,xing2025stabilizing}.
In MJX, reverse mode through the constraint solve unrolls a fixed number of solver iterations, and more stable gradients requires modifications such as adaptive integration and a backward-only contact-from-distance mechanism~\citep{paulus2025diffmjx}.

Implicit differentiation applies the implicit function theorem to the optimality condition that defines a converged solution, rather than differentiating the solver iterations used to find it.
In deep learning, implicit differentiation underlies optimization layers and equilibrium models~\citep{amos2017optnet,agrawal2019differentiable,bai2019deep,el2021implicit}, with some methods approximating the exact implicit backward solve to reduce its cost~\citep{geng2021training,fung2022jfb}.
For rigid-body simulation, Dojo~\citep{howell2022dojo} implicitly differentiates the relaxed nonlinear complementarity problem solved by its interior-point method, while Simple~\citep{lelidec2024simple} implicitly differentiates the unrelaxed frictional-contact problem and provides differentiable collision detection for contact points and normals.
For soft-body simulation,~\citet{rojas2021differentiable} implicitly differentiate energy-minimizing state transitions and use reverse-mode autodiff for local energy derivatives.
\citet{liang2019differentiable} use implicit differentiation for cloth simulation using localized impact zones and QR decomposition, which \citet{qiao2020scalable} extend to nonlinear constraints for coupling cloth with non-articulated rigid bodies.
Our hybrid analytic differentiability approach combines implicit differentiation, auto-differentiation, and custom analytic derivatives, allowing us to compute gradients of the full MuJoCo simulation step while leaving its forward dynamics unchanged.

Other custom approaches derive analytic backward equations tailored to their simulation formulations.
Nimble~\citep{werling2021nimble} derives sparse analytical gradients through its linear complementarity formulation of inelastic contact, and ADD~\citep{geilinger2020add} combines analytically differentiable frictional contact with fully implicit time integration.
DiffXPBD~\citep{stuyck2023diffxpbd} differentiates XPBD constraint corrections for cloth and volumetric soft bodies.
For soft-body dynamics with implicit time integration, PolyFEM~\citep{huang2024differentiable} uses the adjoint method to obtain derivatives for finite element discretization along higher-order time integration with contact and friction, while DiffPD~\citep{du2021diffpd} accelerates backpropagation by reusing factorization from the forward projective dynamics solve.
Implicit time integration yields more stable forward dynamics at larger time steps~\citep{baraff1998large} and can improve gradient stability, but method-specific backward passes can be cumbersome to derive and maintain despite exploiting solver structure.
Our approach adds an opt-in backward pass to a ``production-ready'' physics engine, reusing forward code and applying auto-differentiation, with custom derivatives only where needed.

Gradients through contact dynamics can still be uninformative for optimization.
First-order estimators can be biased or have high variance~\citep{suh2022}, and discrete time stepping can require time-of-impact corrections~\citep{zhong2022,zhong2023improving}.
Prior work obtains differentiable contact using signed distance fields~\citep{strecke2021diffsdfsim,turpin2023fast}, differentiable convex collision queries~\citep{tracy2022diffpills,tracy2023differentiable}, randomized smoothing~\citep{montaut2023differentiable}, or a single-level formulation combining collision detection with contact resolution~\citep{lecleac2023single}.
\citet{macklin2020primal} demonstrate reverse-mode trajectory optimization through a primal contact model smoothed to $\mathrm{C}^2$ continuity.
MuJoCo's soft-contact formulation is convex and analytically invertible~\citep{todorov2014convex}, with a smooth constraint penalty that is globally $\mathrm{C}^1$ and piecewise $\mathrm{C}^2$.
In this work, we leave MuJoCo's forward contact model and collision pipeline unchanged, holding the discrete choices made by the forward pass fixed while differentiating the resulting contact points, frames, and distances.

\section{Background}
\label{sec:background}

Multi-joint rigid-body dynamics is classically posed using unilateral constraints and nonsmooth friction laws~\citep{moreau1988unilateral,stewart2000rigid}.
MuJoCo instead softens contacts and constraints so that forward dynamics arise from unconstrained convex optimization over accelerations, which also yields inverse dynamics that can be computed analytically~\citep{todorov2011convex,todorov2012mujoco,todorov2014convex}.
Our notation follows MuJoCo's \href{https://mujoco.readthedocs.io/en/stable/computation/index.html}{documentation}, see Table~\ref{tab:notation} in Appendix~\ref{sec:notation} for a complete description of definitions.
In Appendix~\ref{sec:constraint-model}, we also review MuJoCo's constraint model covering the soft-constraint penalty, reference acceleration, and constraint solver.

\subsection{MuJoCo formulation}
\label{sec:mujoco}

In generalized coordinates, let $\bm{q}\in\mathbb{R}^{n_q}$ denote position and $\bm{v},\dot{\bm{v}}\in\mathbb{R}^{n_v}$ denote velocity and acceleration.
Ball and free joints represent rotation with four quaternion coordinates but angular velocity with three components, so $n_q\ge n_v$ and we use $\bm{v}$ rather than $\dot{\bm{q}}$ for velocity.
The continuous-time equations of motion are :
\begin{equation}
M(\bm{q})\dot{\bm{v}}+\bm{c}(\bm{q},\bm{v})
=\bm{\tau}(\bm{q},\bm{v},\bm{u})+J(\bm{q})^{\top}\bm{f}(\bm{q},\bm{v},\bm{\tau}),
\label{eq:eom}
\end{equation}
where $M(\bm{q})\succ0$ is the joint-space inertia, $\bm{c}$ is the Coriolis, centrifugal, and gravitational bias force, $\bm{u}$ is the control input, and $\bm{\tau}$ collects passive, actuation, and externally applied forces.
All model-dependent quantities implicitly depend on the model parameters $\Theta$, which we omit from their argument lists.
The active equality, limit, friction, and contact rows form the constraint Jacobian $J(\bm{q})\in\mathbb{R}^{n_c\times n_v}$, and the constraint forces are $\bm{f}(\bm{q},\bm{v},\bm{\tau})\in\mathbb{R}^{n_c}$.
After the constraint solve, a discrete-time integrator advances the state with time step $h$ :
\begin{align}
\bm{v}_{t+h}&=\bm{v}_t+h\dot{\bm{v}}^{*},
&&\text{semi-implicit Euler (\texttt{Euler})},
\label{eq:euler}\\
\bm{v}_{t+h}&=\bm{v}_t+h\widehat M^{-1}M\dot{\bm{v}}^{*},
&&\text{implicit-in-velocity Euler (\texttt{implicit}, \texttt{implicitfast})},
\label{eq:implicit}\\
\bm{q}_{t+h}&=\bm{q}_t\boxplus h\bm{v}_{t+h},
\label{eq:position-update}
\end{align}
where $\widehat M=M-hD_{\mathcal{I}}$ is the modified inertia matrix.
To approximate the full velocity Jacobian $\partial(\bm{\tau}-\bm{c}+J^{\top}\bm{f})/\partial\bm{v}$, \texttt{implicit} uses $D_{\mathcal{I}}=\partial(\bm{\tau}-\bm{c})/\partial\bm{v}$, while \texttt{implicitfast} uses a cheaper symmetric approximation for articulated bodies ($D_{\mathcal{I}}=(A+A^{\top})/2$ with $A=\partial\bm{\tau}/\partial\bm{v}$) and matches \texttt{implicit} for standalone free bodies.
The $\boxplus$ operator denotes addition for hinge, slide, and free-joint translation, and quaternion integration for ball and free-joint rotations.

After kinematics, inertia computation, collision detection, constraint assembly, and smooth force evaluation, MuJoCo obtains the acceleration by solving the following reduced primal problem (Gauss's principle of least constraint plus a soft-constraint penalty) :
\begin{equation}
\dot{\bm{v}}^{*}=\argmin_{\bm{x}\in\mathbb{R}^{n_v}} C(\bm{x}),
\qquad
C(\bm{x})=\underbrace{\tfrac12\left\lVert \bm{x}-M^{-1}(\bm{\tau}-\bm{c})\right\rVert_M^2}_{\text{Gauss's principle}}
+\underbrace{s\!\left(J\bm{x}-\bm{a}_{\mathrm{ref}}\right)}_{\text{soft constraint}},
\label{eq:primal}
\end{equation}
where $\lVert\bm{z}\rVert_M^2=\bm{z}^{\top}M\bm{z}$ is the squared $M$-norm and $\bm{a}_{\mathrm{ref}}\in\mathbb{R}^{n_c}$ is the reference acceleration for constraint stabilization.
The soft-constraint penalty $s:\mathbb{R}^{n_c}\to\mathbb{R}$ is convex, globally $\mathrm{C}^1$, and also piecewise $\mathrm{C}^2$ (Appendix~\ref{sec:constraint-model}).
The quadratic Gauss term has Hessian $M\succ0$ and the soft-constraint penalty is convex, thus $C$ is strongly convex in the $M$-norm and has a unique global minimizer.

The reduced primal problem is unconstrained and convex, so its unique minimizer is characterized by the stationarity condition $\nabla_{\bm{x}}C(\dot{\bm{v}}^{*})=0$.
Let $\bm{y}=J\dot{\bm{v}}^{*}-\bm{a}_{\mathrm{ref}}$ denote the constraint-space acceleration relative to the reference acceleration at this minimizer.
Since $\nabla_{\bm{z}}\lVert\bm{z}\rVert_M^2=2M\bm{z}$ for symmetric $M$, differentiating $C$ at the minimizer gives :
\begin{align}
\bm{0}
&=\nabla_{\bm{x}}C(\dot{\bm{v}}^{*}) \nonumber\\
&=M\left(\dot{\bm{v}}^{*}-M^{-1}(\bm{\tau}-\bm{c})\right)+J^{\top}\nabla s(\bm{y}) \nonumber\\
&=M\dot{\bm{v}}^{*}+\bm{c}-\bm{\tau}+J^{\top}\nabla s(\bm{y}).
\end{align}
This yields MuJoCo's analytical inverse-dynamics identity in the presence of soft constraints :
\begin{equation}
M\dot{\bm{v}}^{*}+\bm{c}
=\bm{\tau}-J^{\top}\nabla s(\bm{y}),
\label{eq:stationarity}
\end{equation}
and comparing this identity with Equation~\ref{eq:eom} identifies the constraint force as the negative gradient of the penalty :
\begin{equation}
\bm{f}=-\nabla s(\bm{y}).
\label{eq:force-law}
\end{equation}
In forward dynamics, the constraint solver minimizes Equation~\ref{eq:primal} to find $\dot{\bm{v}}^{*}$ given $(\bm{q},\bm{v},\bm{u})$.
For given $(\bm{q},\bm{v},\dot{\bm{v}})$, then $\bm{y}$ is known, so inverse dynamics computes $\bm{f}$ and $\bm{\tau}$ analytically without an iterative solve.
Both depend on the constraint model which defines $s(\cdot)$ and $\bm{a}_{\mathrm{ref}}$ (Appendix~\ref{sec:constraint-model}).

\section{Hybrid Analytic Differentiability}
\label{sec:method}

\begin{figure}[t]
  \centering
  \includegraphics[width=\linewidth]{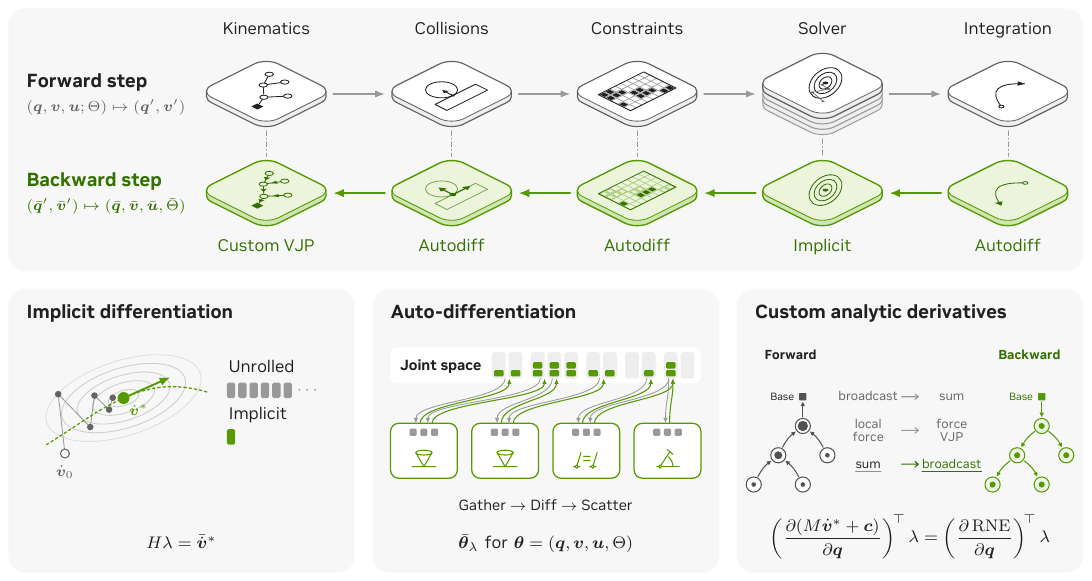}
  \caption{\textbf{Components of hybrid analytic differentiability.}
  The backward pass combines implicit differentiation (adjoint method, with a single linear solve reusing the forward solver's Hessian), auto-differentiation of local loop-free kernels, and custom analytic derivatives for kinematic and inertial tree recursions.
  Implementation requires no changes to forward simulation.
  }
  \label{fig:approach}
\end{figure}

Consider a physics engine forward pass as a composite map with four parts :
\begin{equation}
F:\;(\bm{q}_t,\bm{v}_t,\bm{u}_t;\Theta)\longmapsto(\bm{q}_{t+h},\bm{v}_{t+h}).
\label{eq:stepmap}
\end{equation}
\begin{enumerate}[label=(\arabic*)]
  \item \textbf{Kinematics, inertia, collisions:} forward kinematics computes body \& geometry poses, Composite Rigid-Body (CRB) algorithm forms $M$, and collision detection identifies contacting geometry pairs, with narrowphase queries to compute contact points, distances, \& normals.
  \item \textbf{Constraint and force assembly:} constraint assembly builds the constraint rows to form the constraint Jacobian $J(\bm{q})$, constraint residuals $\bm{r}(\bm{q})$ and constraint-space projected velocities $J(\bm{q})\bm{v}$ determine $\bm{a}_{\mathrm{ref}}$, Recursive Newton-Euler (RNE) algorithm computes bias force $\bm{c}$, and smooth force evaluation assembles $\bm{\tau}$.
  \item \textbf{Acceleration and constraint solves:} mass-matrix factorization followed by back-substitution precomputes the smooth acceleration $M^{-1}(\bm{\tau}-\bm{c})$, and an iterative solver obtains $\dot{\bm{v}}^{*}$ by repeatedly determining each row's constraint state and computing $\bm{f}=-\nabla s(\bm{y})$.
  \item \textbf{Time integration:} the integrator advances the state with time step $h$.
\end{enumerate}

The backward pass maps the next-state cotangents $(\adj{\bm{q}}_{t+h},\adj{\bm{v}}_{t+h})$ to $(\adj{\bm{q}}_t,\adj{\bm{v}}_t,\adj{\bm{u}}_t,\adj{\Theta})$, and the engine stores the resulting cotangents in \texttt{.grad} arrays.
Our hybrid analytic differentiability approach (Figure~\ref{fig:approach}) composes implicit differentiation of the converged constraint solution, auto-differentiation of local loop-free kernels, and custom analytic Jacobians for kinematic and inertial tree recursions.

\begin{asideleftbar}
\textsl{Derivative notation.}
Following \citet{griewank2008evaluating}, bars denote the cotangent vectors propagated by reverse mode.
The adjoint of a linear map $A$ is the operator $A^{*}$ satisfying $\langle A\bm{x},\bm{y}\rangle=\langle\bm{x},A^{*}\bm{y}\rangle$, with $A^{*}=A^{\top}$ under the Euclidean inner product.
For $\bm{y}=f(\bm{x})$, reverse mode uses a vector-Jacobian product (VJP) to apply the Jacobian adjoint to the output cotangent $\adj{\bm{y}}$ and produce the input cotangent $\adj{\bm{x}}=\left(\partial\bm{y}/\partial\bm{x}\right)^{\!\top}\adj{\bm{y}}$.
For a scalar-valued function $g:\mathbb{R}^n\to\mathbb{R}$, we use $\nabla_{\bm{x}}g=\left(\partial g/\partial\bm{x}\right)^{\!\top}$ to denote its gradient and $\nabla_{\bm{x}}^2g=\partial(\nabla_{\bm{x}}g)/\partial\bm{x}$ to denote its Hessian.
We write Jacobians of vector-valued maps as $\partial(\cdot)/\partial(\cdot)$.
\end{asideleftbar}

Denote $\bm{z}$ for the next state, $\mathcal{I}$ for time integration, and $\bm{\theta}=(\bm{q},\bm{v},\bm{u},\Theta)$ for the step inputs, omitting time indices for convenience.
The forward pass computes $\bm{z}=F(\bm{\theta})=\mathcal{I}\!\left(\bm{\theta},\dot{\bm{v}}^{*}(\bm{\theta})\right)$.
By the multivariable chain rule :
\begin{equation}
\frac{\partial\bm{z}}{\partial\bm{\theta}}
=\frac{\partial\mathcal{I}}{\partial\bm{\theta}}
\frac{\partial\bm{\theta}}{\partial\bm{\theta}}
+\frac{\partial\mathcal{I}}{\partial\dot{\bm{v}}^{*}}
\frac{\partial\dot{\bm{v}}^{*}}{\partial\bm{\theta}}
=\frac{\partial\mathcal{I}}{\partial\bm{\theta}}
+\frac{\partial\mathcal{I}}{\partial\dot{\bm{v}}^{*}}
\frac{\partial\dot{\bm{v}}^{*}}{\partial\bm{\theta}}.
\label{eq:step-chain}
\end{equation}
For the integration step, reverse mode produces the acceleration cotangent $\adj{\dot{\bm{v}}}^{*}=\left(\partial\mathcal{I}/\partial\dot{\bm{v}}^{*}\right)^{\!\top}\adj{\bm{z}}$.
Applying the transpose of Equation~\ref{eq:step-chain}, we have :
\begin{equation}
\adj{\bm{\theta}}=\left(\frac{\partial\bm{z}}{\partial\bm{\theta}}\right)^{\!\top}\adj{\bm{z}}=\left(
\frac{\partial\mathcal{I}}{\partial\bm{\theta}}
+\frac{\partial\mathcal{I}}{\partial\dot{\bm{v}}^{*}}
\frac{\partial\dot{\bm{v}}^{*}}{\partial\bm{\theta}}
\right)^{\!\top}\adj{\bm{z}}=\underbrace{\left(\frac{\partial\mathcal{I}}{\partial\bm{\theta}}\right)^{\!\top}\adj{\bm{z}}}_{\text{through }\mathcal{I}}
+\underbrace{\left(\frac{\partial\dot{\bm{v}}^{*}}{\partial\bm{\theta}}\right)^{\!\top}\adj{\dot{\bm{v}}}^{*}}_{\text{through }\dot{\bm{v}}^{*}}.
\label{eq:step-adjoint}
\end{equation}
We can compute the first term through $\mathcal{I}$ using reverse-mode differentiation, and the second term through $\dot{\bm{v}}^{*}$ using implicit differentiation by applying the implicit function theorem (IFT) :
\begin{equation}
\adj{\bm{\theta}}=\left(\frac{\partial\mathcal{I}}{\partial\bm{\theta}}\right)^{\!\top}\adj{\bm{z}}
\underbrace{-\left(\frac{\partial\nabla_{\bm{x}}C}{\partial\bm{\theta}}\right)^{\!\top}\lambda}_{\adj{\bm{\theta}}_{\lambda}}.
\label{eq:step-ift-adjoint}
\end{equation}
The backward multiplier $\lambda\in\mathbb{R}^{n_v}$ is the unique solution of $H\lambda=\adj{\dot{\bm{v}}}^{*}$, where $H$ is the forward Newton solver's Hessian, shown in Section~\ref{sec:ift}.
We evaluate the resulting VJPs for $\adj{\bm{\theta}}_{\lambda}$ using auto-differentiation for local loop-free kernels and custom analytic derivatives for kinematic and inertial tree recursions, described in Section~\ref{sec:vjp}.
For the implicit velocity update (Equation~\ref{eq:implicit}), we combine autodiff with another adjoint solve to obtain $\adj{\dot{\bm{v}}}^{*}$, which determines the right-hand side of the linear system for $\lambda$, see Appendix~\ref{sec:implicit-integration}.
For the explicit velocity update (Equation~\ref{eq:euler}), autodiff alone suffices.

The step map $F$ is piecewise $\mathrm{C}^1$.
At solver convergence, the backward computes the exact derivative with the forward pass's discrete choices and constraint states held fixed, while still differentiating contact geometry.
Let $\kappa(\bm{\theta})$ denote the contact pairs, constraint states, and other discrete choices made by the forward pass.
Where $\kappa$ remains locally constant, $F$ coincides with the selected branch $F_{\kappa}$ on a neighborhood of $\bm{\theta}$, so $\partial F/\partial\bm{\theta}=\partial F_{\kappa}/\partial\bm{\theta}$.

\subsection{Implicit differentiation}
\label{sec:ift}

We differentiate the first-order optimality condition at the converged solution, rather than unrolling the solver iterations used to find it.
We write $C(\bm{x};\bm{\theta})$ to make the input dependence clear.
From Equation~\ref{eq:stationarity}, at the converged solution $\bm{x}=\dot{\bm{v}}^{*}$ :
\begin{equation}
\bm{0}
=\nabla_{\bm{x}}C(\dot{\bm{v}}^{*};\bm{\theta})
=\underbrace{\mathstrut M\dot{\bm{v}}^{*}}_{\text{inertial force}}
-\underbrace{\mathstrut(\bm{\tau}-\bm{c})}_{\text{smooth force}}
-\underbrace{\mathstrut J^{\top}\bm{f}}_{\text{constraint force}}.
\label{eq:ift-stationarity}
\end{equation}
Recall that reduced primal program is convex and unconstrained.
Thus the KKT conditions reduce to the stationarity condition, where $x$ minimizes $C$ exactly when $\nabla_x C = 0$, and equivalently the equations of motion, by Equation~\ref{eq:force-law}.

The stationarity condition implicitly defines the acceleration $\dot{\bm{v}}^{*}(\bm{\theta})$ from the forward's inputs.
Since $C$ is piecewise $\mathrm{C}^2$, then $\nabla_{\bm{x}}C$ is continuously differentiable within each region where the forward pass's discrete choices and constraint states are locally constant.
Applying the implicit function theorem (IFT) to Equation~\ref{eq:ift-stationarity} to differentiate with respect to $\bm{\theta}$ :
\begin{equation}
\frac{\partial\nabla_{\bm{x}}C}{\partial\bm{x}}
\frac{\partial\dot{\bm{v}}^{*}}{\partial\bm{\theta}}
+\frac{\partial\nabla_{\bm{x}}C}{\partial\bm{\theta}}
=0.
\label{eq:ift-differential}
\end{equation}
The second term is the partial derivative with respect to $\bm{\theta}$ at fixed $\bm{x}$, or equivalently the mixed partial $\partial^2C/(\partial\bm{x}\,\partial\bm{\theta})$.
Solving Equation~\ref{eq:ift-differential} gives :
\begin{equation}
\frac{\partial\dot{\bm{v}}^{*}}{\partial\bm{\theta}}
=-H^{-1}\frac{\partial\nabla_{\bm{x}}C}{\partial\bm{\theta}},
\qquad
H\equiv\frac{\partial\nabla_{\bm{x}}C}{\partial\bm{x}}.
\label{eq:ift-forward}
\end{equation}
Note that $H$ is the Newton solver's Hessian (Appendix~\ref{sec:constraint-model}) :
\begin{equation}
H
=\nabla_{\bm{x}}^2C
=M+J^{\top}\nabla^2s(\bm{y})J
\succ0.
\label{eq:ift-hessian}
\end{equation}
Since $H$ is positive definite, it is invertible, which satisfies the conditions to apply the implicit function theorem.
For reverse mode, we can then apply the transpose of Equation~\ref{eq:ift-forward} to $\adj{\dot{\bm{v}}}^{*}$ :
\begin{equation}
\left(\frac{\partial\dot{\bm{v}}^{*}}{\partial\bm{\theta}}\right)^{\!\top}\adj{\dot{\bm{v}}}^{*}
=-\left(\frac{\partial\nabla_{\bm{x}}C}{\partial\bm{\theta}}\right)^{\!\top}(H^{\top})^{-1}\adj{\dot{\bm{v}}}^{*},
\label{eq:ift-transpose}
\end{equation}
where equality follows from $(AB)^{\top}=B^{\top}A^{\top}$ and $(A^{-1})^{\top}=(A^{\top})^{-1}$.
Define the backward multiplier $\lambda=(H^{\top})^{-1}\adj{\dot{\bm{v}}}^{*}$.
Since $H$ is symmetric positive definite, the backward can solve a linear system with a unique solution for $\lambda$ and then compute the IFT cotangent term $\adj{\bm{\theta}}_{\lambda}$ :
\begin{equation}
\boxed{
H\lambda=\adj{\dot{\bm{v}}}^{*},
\qquad
\adj{\bm{\theta}}_{\lambda}=-\left(\frac{\partial\nabla_{\bm{x}}C}{\partial\bm{\theta}}\right)^{\!\top}\lambda.
}
\label{eq:ift-reverse}
\end{equation}
Equation~\ref{eq:ift-reverse} computes the reverse-mode backward through $\dot{\bm{v}}^{*}(\bm{\theta})$, propagating the acceleration cotangent $\adj{\dot{\bm{v}}}^{*}$ to the IFT cotangent $\adj{\bm{\theta}}_{\lambda}$.
Adding $\adj{\bm{\theta}}_{\lambda}$ to the step-input cotangent term from time integration yields the full step adjoint of $F$ in Equation~\ref{eq:step-ift-adjoint}.
The same $\lambda$ is reused for every step-input VJP, so the implicit backward requires only one linear solve.
This is classically known as the adjoint (state) method~\citep{mcnamara2004fluid, geilinger2020add, huang2024differentiable}, and in Section~\ref{sec:vjp} we show how to effectively combine it with reverse-mode autodiff for differentiable simulation.

LCP-based approaches~\citep{belbuteperes2018endtoend,werling2021nimble} commonly use the dual formulation, as does MuJoCo's Projected Gauss-Seidel (PGS) solver, which was the default before the Newton solver.
Differentiating the dual's Delassus operator $A=JM^{-1}J^\top\in\mathbb{R}^{n_c\times n_c}$ requires extra mass-matrix solves for derivatives of the inverse inertia $M^{-1}$, even if $A$ is applied matrix-free.
By differentiating the primal, we can leverage the forward Newton solver's Hessian and compute exact inertia derivatives through an RNE identity without differentiating CRB (Section~\ref{sec:vjp}).

We construct $H$ at the converged $\dot{\bm{v}}^{*}$ using the same code as the forward solver.
The forward solver updates $\bm{y}$ incrementally, so we use the converged acceleration to recompute $\bm{y}=J\dot{\bm{v}}^{*}-\bm{a}_{\mathrm{ref}}$, the constraint forces, and the constraint states before assembling $H$.
Since the backward differentiates the converged solution, it can bypass the line search and solver warmstart.
No intermediate solver iterates are stored, so backward memory does not grow with the number of solver iterations.

\subsection{Auto-differentiation and custom analytic derivatives}
\label{sec:vjp}

After obtaining $\lambda$, we can compute the VJPs in Equation~\ref{eq:ift-reverse} by differentiating with respect to each step input $\bm{\theta}$, holding $\lambda$, $\dot{\bm{v}}^{*}$, and all other step inputs fixed.
Splitting the stationarity residual of Equation~\ref{eq:ift-stationarity} into its inertial, smooth, and constraint terms gives the cotangents :
\begin{align}
\adj{\bm{\theta}}_{\lambda}
&=-\left[
\frac{\partial}{\partial\bm{\theta}}\left[\lambda^{\top}M(\bm{q})\dot{\bm{v}}^{*}\right]
-\frac{\partial}{\partial\bm{\theta}}\left[\lambda^{\top}(\bm{\tau}(\bm{q},\bm{v},\bm{u})-\bm{c}(\bm{q},\bm{v}))\right]
+\frac{\partial}{\partial\bm{\theta}}\left[(J(\bm{q})\lambda)^{\top}\nabla s(\bm{y}(\bm{q},\bm{v}))\right]
\right]^{\!\top}
\label{eq:vjp-residual}\\
&=-\Biggl[\,\frac{\partial}{\partial\bm{\theta}}\sum_k\phi_k(\underbrace{\vphantom{\sum_k\left(\frac{\partial\bm{\xi}_k}{\mathstrut\partial\bm{\theta}}\right)^{\!\top}\adj{\bm{\xi}}_k}\bm{\xi}_k(\bm{\theta};\lambda,\dot{\bm{v}}^{*})}_{\text{\strut gather}})\,\Biggr]^{\!\top}
=-\sum_k\left(\frac{\partial\bm{\xi}_k}{\mathstrut\partial\bm{\theta}}\right)^{\!\top}
\underbrace{\vphantom{\sum_k\left(\frac{\partial\bm{\xi}_k}{\mathstrut\partial\bm{\theta}}\right)^{\!\top}\adj{\bm{\xi}}_k}\left(\frac{\partial\phi_k}{\mathstrut\partial\bm{\xi}_k}\right)^{\!\top}}_{\text{\strut dif\mbox{f}}}
=-\sum_k
\underbrace{\vphantom{\sum_k}\left(\frac{\partial\bm{\xi}_k}{\mathstrut\partial\bm{\theta}}\right)^{\!\top}\adj{\bm{\xi}}_k}_{\text{\strut scatter}}.
\label{eq:vjp-scatter-diff}
\end{align}
We write $\phi_k(\cdot)$ for the scalar contraction functions whose values sum to $\lambda^{\top}\nabla_{\bm{x}}C$, each taking intermediate inputs $\bm{\xi}_k(\cdot)$ assembled by \texttt{gather}, with corresponding cotangent $\adj{\bm{\xi}}_k=\left(\partial\phi_k/\partial\bm{\xi}_k\right)^{\top}$.
We evaluate the step-input VJPs as contractions with $\lambda$ through these intermediates, without forming the full Jacobian matrices.
Our hybrid backward pass uses (\texttt{gather} $\rightarrow$ \texttt{diff} $\rightarrow$ \texttt{scatter}) stages to differentiate the scalar contractions in Equation~\ref{eq:vjp-scatter-diff}, with custom analytic derivatives where needed.
After \texttt{gather} assembles intermediates, \texttt{diff} computes $\adj{\bm{\xi}}_k$ using autodiff with output cotangent $1$, or custom analytic derivatives.
Then \texttt{scatter} computes $\left(\partial\bm{\xi}_k/\partial\bm{\theta}\right)^{\top}\adj{\bm{\xi}}_k$, the VJP of \texttt{gather}, whose negated sum over $k$ produces $\adj{\bm{\theta}}_{\lambda}$.

In practice, the physics engine assembles inertial, smooth, and constraint forces in Equation~\ref{eq:ift-stationarity} through many nested intermediate computations.
To simplify notation, we can consolidate nested computations into the definitions of $\phi_k$ and $\bm{\xi}_k$, using the chain rule to account for nesting.
We reuse forward functions across \texttt{gather}, \texttt{diff}, and \texttt{scatter}, such as when evaluating constraint force laws and replaying contact geometry.
Autodiff can support local loop-free kernels (including fixed-bound loops unrolled during compilation), while tree traversals in \texttt{gather} and \texttt{scatter} use dynamic loops.
Custom analytic derivatives propagate cotangents through those kinematic and inertial tree recursions.

To compute the position cotangent $\adj{\bm{q}}_{\lambda}$, we combine the inertial and bias forces in Equation~\ref{eq:vjp-residual} into the scalar contraction $\phi_d=\lambda^{\top}\bigl[M(\bm{q})\dot{\bm{v}}^{*}+\bm{c}(\bm{q},\bm{v})\bigr]$.
Using the analytical derivatives of RNE~\citep{carpentier2018analytical,plancher2022grid,sundaralingam2026curobov2}, we can compute $(\partial\phi_d/\partial\bm{q})^{\top}$ in a single backward pass (Appendix~\ref{sec:rne-q-derivative}).
This allows us to avoid differentiating through the CRB algorithm that assembles $M(\bm{q})$ or explicitly forming $\partial M/\partial\bm{q}$.
In Appendix~\ref{sec:vjp-cotangents}, we explicitly derive the cotangent for each step input---velocity, position, control, model parameters---and their corresponding \texttt{gather}--\texttt{diff}--\texttt{scatter} formulations.

\section{Experiments}
\label{sec:experiments}

Our experiments aim to address the following questions :
\begin{itemize}
    \item \textbf{Q1. Optimization through contact.} Can the gradients support initial value problems, trajectory optimization, and system identification?
    \item \textbf{Q2. Performance.} How do runtime and memory usage scale with the number of parallel worlds and solver iterations, and how do they compare with source-to-source auto-differentiation?
\end{itemize}

\subsection{Optimization through contact}

We evaluate gradient-based optimization across 16 different tasks (Figure~\ref{fig:overview}).
Appendix~\ref{sec:task-definitions} defines each task, with Table~\ref{tab:task-settings} listing the simulation and optimization hyperparameters.
We report results for 12 tasks in this section, and for 4 DMC Suite tasks in Appendix~\ref{sec:dmsuite} (Figure~\ref{fig:dmsuite}).
We use the Adam optimizer for its adaptive per-parameter learning rates, which helps convergence across gradient magnitudes.
For longer-horizon tasks, we use truncated backpropagation through time.
We randomize initial conditions per environment, and normalize progress to zero at start and one at the goal.

\subsubsection{Initial value problems}

\begin{figure}[!t]
  \centering
  \includegraphics[width=.88\linewidth]{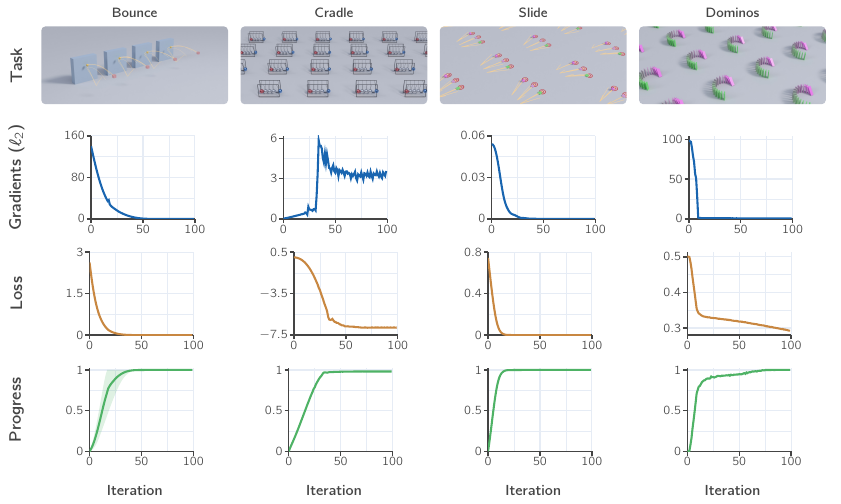}
  \caption{\textbf{Results for initial value problems.} Curves show means over 64 randomized environments (4 for Bounce). Shading indicates 95\% confidence intervals for progress.}
  \label{fig:ivp}
\end{figure}

Bounce and Slide optimize launch velocities to reach target positions after rebounding or frictional sliding.
Cradle optimizes one ball's initial velocity so the ball at the opposite end swings upward with maximum energy.
Dominos optimizes a push force applied at the first time step to topple the chain quickly.
Within 100 updates, mean normalized progress exceeds 0.98 on all four tasks (Figure~\ref{fig:ivp}).

\subsubsection{Trajectory optimization}

\begin{figure}[!t]
  \centering
  \includegraphics[width=.88\linewidth]{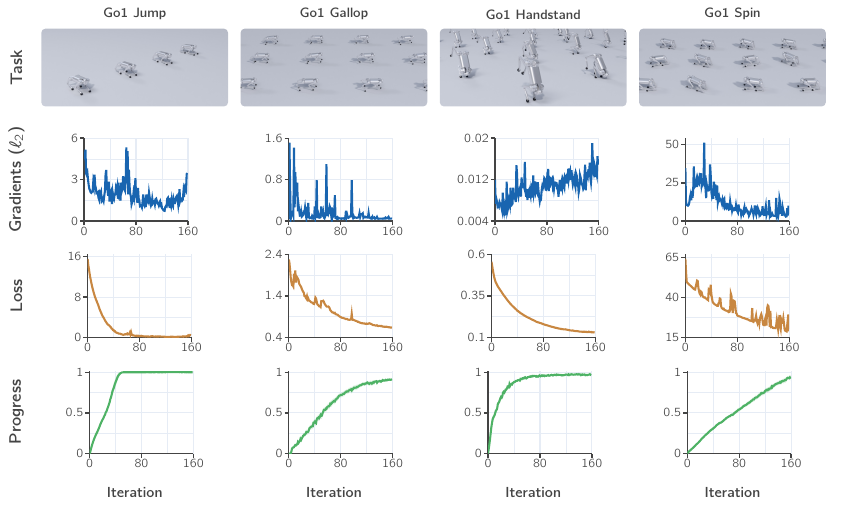}
  \caption{\textbf{Results for trajectory optimization.} Curves show means over 64 randomized environments (4 for Go1 Jump). Shading indicates 95\% confidence intervals for progress.}
  \label{fig:trajopt}
\end{figure}

For Unitree Go1, we optimize open-loop joint trajectories for jumping, galloping, handstands, and spinning.
The controls are updated using gradients through the simulated rollout.
Figure~\ref{fig:trajopt} shows that all four motions are successfully produced after 160 updates.

\subsubsection{System identification}

\begin{figure}[!t]
  \centering
  \includegraphics[width=.88\linewidth]{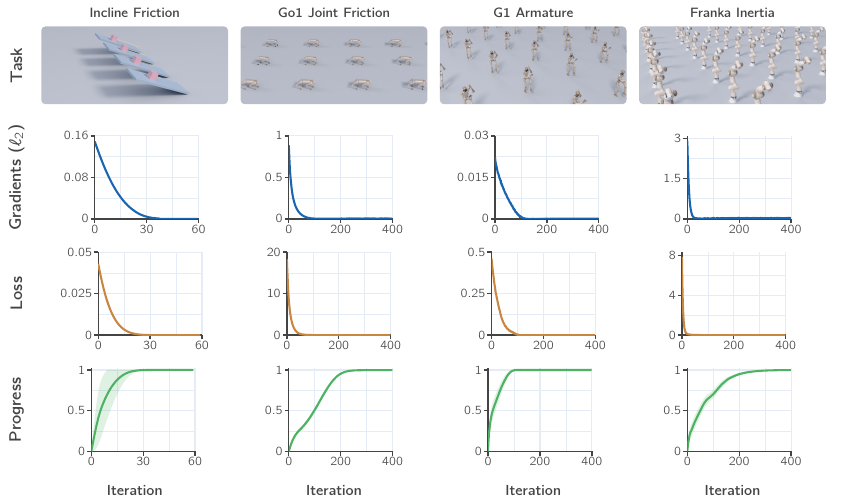}
  \caption{\textbf{Results for system identification.} Curves show means over 64 randomized environments (4 for Incline Friction). Shading indicates 95\% confidence intervals for progress.}
  \label{fig:sysid}
\end{figure}

On Incline, we adjust surface friction to keep a box from sliding.
For the robots, we fit reference joint motions by updating joint friction and damping on Go1 quadruped, armature scale on G1 humanoid, and per-link inertial scales on Franka arm.
We keep PD gains fixed, since jointly fitting gains and physical parameters is non-unique under position control~\citep{bjelonic2025towards}.
The final losses are over three orders of magnitude below initial values, and progress shows that the correct reference values are obtained (Figure~\ref{fig:sysid}).

\subsection{Performance}

\begin{figure}[H]
  \centering
  \includegraphics[width=\linewidth]{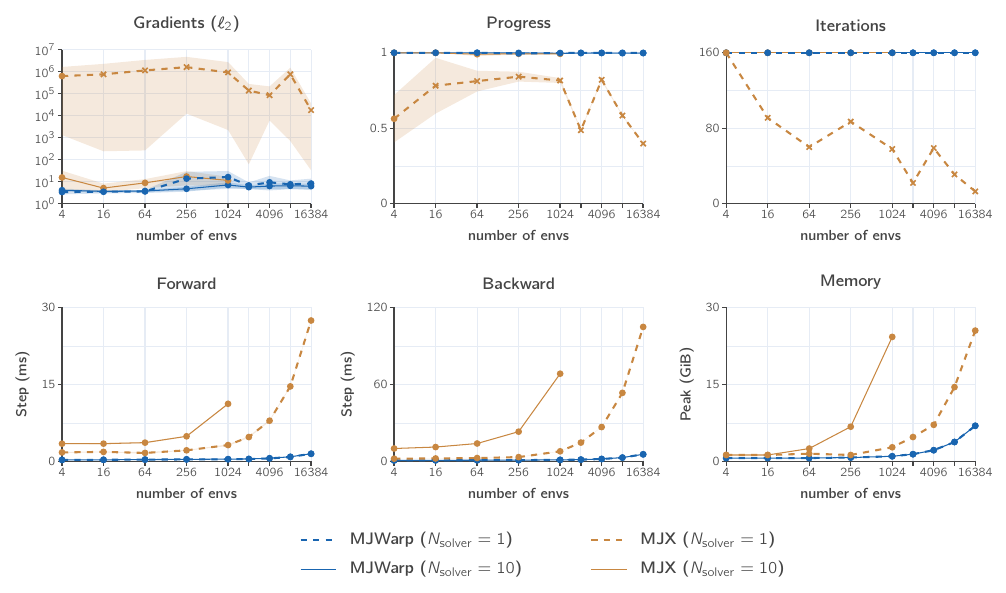}
  \caption{\textbf{Performance results for MJWarp and MJX on Go1 Jump.}
  Dashed lines show $N_{\mathrm{solver}}=1$ and $N_{\mathrm{linesearch}}=4$ with warmstart disabled.
  Solid lines show $N_{\mathrm{solver}}=10$ and $N_{\mathrm{linesearch}}=20$ with warmstart enabled.
  Points show means at each environment count. Shading indicates 95\% confidence intervals for gradients and progress.}
  \label{fig:perf-mjx}
\end{figure}

We sweep a range of environments counts, comparing our implementation of Differentiable MJWarp to MJX, see Figure~\ref{fig:perf-mjx}.
With 1,024 environments, 10 Newton iterations, $N_{\mathrm{linesearch}}=20$, and warmstart enabled, MJWarp completes 160 optimizer updates in approximately 2\,min 7\,s, compared with 1\,h 25\,min 45\,s for MJX on an NVIDIA GeForce RTX 5090.
MJX took $40.6\times$ as long.
Note that MJX does not currently support gradients $N_{solver}>1$; we modify MJX to replace the non-differentiable dynamic while loop in the solver implementation with a differentiable scan operation (which requires static allocation).
The reported MJWarp measurements reflect an early version of our implementation, and we expect that kernel optimizations in both forward and backward code have since improved our performance, reducing wall-clock times and peak GPU memory usage.

\section{Conclusion}
\label{sec:conclusion}

We introduce \emph{hybrid analytic differentiability}, which mixes implicit differentiation, auto-differentiation, and custom analytic derivatives, with each technique matched to the simulator structure it differentiates.
Using this approach, we make the full MuJoCo simulation step differentiable at GPU batch scale with MuJoCo Warp.
Our experiments demonstrate gradients through contact and their application to initial value problems, trajectory optimization, and system identification.
MuJoCo's forward simulation remains unchanged in code and formulation, and the results from the forward pass remain bit-identical.
We open source our implementation~\citep{mjwarp,newton}.
Taken together, this work illustrates that developing a ``production-ready'' differentiable simulator requires reasoning across the programming framework, physical model, numerical solver, and optimization algorithm.

\clearpage

\subsection*{Acknowledgements}

We thank Eric Shi, Erwin Coumans, Anka He Chen, Tuur Stuyck, Mohammad Mohajerani, Denis Zorin, Emo Todorov, Yuval Tassa, Taylor Howell for discussions and feedback on this work.

\bibliographystyle{plainnat}
\makeatletter
\let\@biblabel\NAT@biblabelnum
\let\@bibsetup\NAT@bibsetnum
\def\bibnumfmt#1{[#1]}
\makeatother
\bibliography{refs}

@inproceedings{todorov2012mujoco,
  author    = {Todorov, Emanuel and Erez, Tom and Tassa, Yuval},
  title     = {{MuJoCo}: A physics engine for model-based control},
  booktitle = {IEEE/RSJ IROS},
  year      = {2012},
}

@article{howell2022,
  author  = {Howell, Taylor and Gileadi, Nimrod and Tunyasuvunakool, Saran and Zakka, Kevin and Erez, Tom and Tassa, Yuval},
  title   = {Predictive sampling: Real-time behaviour synthesis with {MuJoCo}},
  journal = {arXiv preprint arXiv:2212.00541},
  year    = {2022},
}

@misc{mjwarp,
  author = {{Google DeepMind} and {NVIDIA}},
  title  = {{MuJoCo Warp} ({MJWarp})},
  year   = {2025},
  url    = {https://github.com/google-deepmind/mujoco_warp},
}

@misc{newton,
  author = {{The Newton Contributors}},
  title  = {{Newton}: {GPU}-accelerated physics simulation for robotics and simulation research},
  year   = {2025},
  url    = {https://github.com/newton-physics/newton},
}

@article{wengert1964simple,
  title     = {A simple automatic derivative evaluation program},
  author    = {Wengert, Robert Edwin},
  journal   = {Communications of the ACM},
  volume    = {7},
  number    = {8},
  pages     = {463--464},
  year      = {1964},
  publisher = {ACM New York, NY, USA},
}

@article{werbos1990backpropagation,
  author    = {Werbos, Paul J},
  title     = {Backpropagation through time: What it does and how to do it},
  journal   = {Proceedings of the IEEE},
  volume    = {78},
  number    = {10},
  pages     = {1550--1560},
  year      = {1990},
  publisher = {IEEE},
}

@inbook{mozer1995focused,
  author    = {Mozer, Michael C.},
  title     = {A focused backpropagation algorithm for temporal pattern recognition},
  booktitle = {Backpropagation: Theory, Architectures, and Applications},
  year      = {1995},
  publisher = {L. Erlbaum Associates Inc.},
  pages     = {137--169},
  numpages  = {33},
}

@book{griewank2008evaluating,
  author    = {Griewank, Andreas and Walther, Andrea},
  title     = {Evaluating derivatives: Principles and techniques of algorithmic differentiation},
  publisher = {SIAM},
  year      = {2008},
}

@misc{warp,
  author       = {Macklin, Miles},
  title        = {{Warp}: A high-performance {Python} framework for {GPU} simulation and graphics},
  howpublished = {NVIDIA GPU Technology Conference (GTC)},
  year         = {2022},
  url          = {https://github.com/NVIDIA/warp},
}

@inproceedings{tillet2019triton,
  title={Triton: an intermediate language and compiler for tiled neural network computations},
  author={Tillet, Philippe and Kung, Hsiang-Tsung and Cox, David},
  booktitle={Proceedings of the 3rd ACM SIGPLAN International Workshop on Machine Learning and Programming Languages},
  pages={10--19},
  year={2019}
}

@article{spector2024thunderkittens,
  title={Thunderkittens: Simple, fast, and adorable ai kernels},
  author={Spector, Benjamin F and Arora, Simran and Singhal, Aaryan and Fu, Daniel Y and R{\'e}, Christopher},
  journal={arXiv preprint arXiv:2410.20399},
  year={2024}
}

@misc{cutile,
  author = {{NVIDIA}},
  title  = {{cuTile Python}},
  year   = {2025},
  url    = {https://github.com/NVIDIA/cutile-python},
}

@inproceedings{abadi2016tensorflow,
  author    = {Abadi, Mart{\'i}n and Barham, Paul and Chen, Jianmin and Chen, Zhifeng and Davis, Andy and Dean, Jeffrey and Devin, Matthieu and Ghemawat, Sanjay and Irving, Geoffrey and Isard, Michael and Kudlur, Manjunath and Levenberg, Josh and Monga, Rajat and Moore, Sherry and Murray, Derek G. and Steiner, Benoit and Tucker, Paul and Vasudevan, Vijay and Warden, Pete and Wicke, Martin and Yu, Yuan and Zheng, Xiaoqiang},
  title     = {{TensorFlow}: A system for large-scale machine learning},
  booktitle = {USENIX OSDI},
  year      = {2016},
}

@inproceedings{paszke2019pytorch,
  author    = {Paszke, Adam and Gross, Sam and Massa, Francisco and Lerer, Adam and Bradbury, James and Chanan, Gregory and Killeen, Trevor and Lin, Zeming and Gimelshein, Natalia and Antiga, Luca and Desmaison, Alban and Kopf, Andreas and Yang, Edward and DeVito, Zachary and Raison, Martin and Tejani, Alykhan and Chilamkurthy, Sasank and Steiner, Benoit and Fang, Lu and Bai, Junjie and Chintala, Soumith},
  title     = {{PyTorch}: An imperative style, high-performance deep learning library},
  booktitle = {NeurIPS},
  year      = {2019},
}

@misc{bradbury2018jax,
  author = {Bradbury, James and Frostig, Roy and Hawkins, Peter and Johnson, Matthew James and Katariya, Yash and Leary, Chris and Maclaurin, Dougal and Necula, George and Paszke, Adam and VanderPlas, Jake and Wanderman-Milne, Skye and Zhang, Qiao},
  title  = {{JAX}: Composable transformations of {Python}+{NumPy} programs},
  year   = {2018},
  url    = {https://github.com/jax-ml/jax},
}

@inproceedings{hu2020difftaichi,
  author    = {Hu, Yuanming and Anderson, Luke and Li, Tzu-Mao and Sun, Qi and Carr, Nathan and Ragan-Kelley, Jonathan and Durand, Fr{\'e}do},
  title     = {{DiffTaichi}: Differentiable programming for physical simulation},
  booktitle = {ICLR},
  year      = {2020},
}

@incollection{moreau1988unilateral,
  author    = {Moreau, Jean J},
  title     = {Unilateral contact and dry friction in finite freedom dynamics},
  booktitle = {Nonsmooth mechanics and Applications},
  pages     = {1--82},
  year      = {1988},
  publisher = {Springer},
}

@inproceedings{baraff1998large,
  author    = {Baraff, David and Witkin, Andrew},
  title     = {Large steps in cloth simulation},
  booktitle = {SIGGRAPH},
  year      = {1998},
}

@article{stewart2000rigid,
  author    = {Stewart, David E},
  title     = {Rigid-body dynamics with friction and impact},
  journal   = {SIAM review},
  volume    = {42},
  number    = {1},
  pages     = {3--39},
  year      = {2000},
  publisher = {SIAM},
}

@inproceedings{todorov2011convex,
  author    = {Todorov, Emanuel},
  title     = {A convex, smooth and invertible contact model for trajectory optimization},
  booktitle = {IEEE ICRA},
  year      = {2011},
}

@inproceedings{todorov2014convex,
  author       = {Todorov, Emanuel},
  title        = {Convex and analytically-invertible dynamics with contacts and constraints: Theory and implementation in {MuJoCo}},
  booktitle    = {IEEE ICRA},
  year         = {2014},
}

@inproceedings{macklin2020primal,
  title={Primal/dual descent methods for dynamics},
  author={Macklin, Miles and Erleben, Kenny and M{\"u}ller, Matthias and Chentanez, Nuttapong and Jeschke, Stefan and Kim, Tae-Yong},
  booktitle={Computer Graphics Forum},
  volume={39},
  number={8},
  pages={89--100},
  year={2020},
  organization={Wiley Online Library}
}

@inproceedings{freeman2021brax,
  author    = {Freeman, C. Daniel and Frey, Erik and Raichuk, Anton and Girgin, Sertan and Mordatch, Igor and Bachem, Olivier},
  title     = {{Brax} -- {A} differentiable physics engine for large scale rigid body simulation},
  booktitle = {NeurIPS Datasets and Benchmarks},
  year      = {2021},
}

@inproceedings{heiden2021neuralsim,
  author    = {Heiden, Eric and Millard, David and Coumans, Erwin and Sheng, Yizhou and Sukhatme, Gaurav S.},
  title     = {{NeuralSim}: Augmenting differentiable simulators with neural networks},
  booktitle = {IEEE ICRA},
  year      = {2021},
}

@article{heiden2023disect,
  author    = {Heiden, Eric and Macklin, Miles and Narang, Yashraj and Fox, Dieter and Garg, Animesh and Ramos, Fabio},
  title     = {Disect: A differentiable simulator for parameter inference and control in robotic cutting},
  journal   = {Autonomous Robots},
  volume    = {47},
  number    = {5},
  pages     = {549--578},
  year      = {2023},
  publisher = {Springer},
}

@inproceedings{turpin2023fast,
  author       = {Turpin, Dylan and Zhong, Tao and Zhang, Shutong and Zhu, Guanglei and Heiden, Eric and Macklin, Miles and Tsogkas, Stavros and Dickinson, Sven and Garg, Animesh},
  title        = {Fast-Grasp'd: Dexterous multi-finger grasp generation through differentiable simulation},
  booktitle    = {IEEE ICRA},
  year         = {2023},
}

@inproceedings{xu2022shac,
  author    = {Xu, Jie and Makoviychuk, Viktor and Narang, Yashraj and Ramos, Fabio and Matusik, Wojciech and Garg, Animesh and Macklin, Miles},
  title     = {Accelerated policy learning with parallel differentiable simulation},
  booktitle = {ICLR},
  year      = {2022},
}

@inproceedings{georgiev2024adaptive,
  title     = {Adaptive Horizon Actor-Critic for Policy Learning in Contact-Rich Differentiable Simulation},
  author    = {Georgiev, Ignat and Srinivasan, Krishnan and Xu, Jie and Heiden, Eric and Garg, Animesh},
  booktitle = {ICML},
  year      = {2024}
}

@inproceedings{xing2025stabilizing,
  author    = {Xing, Eliot and Luk, Vernon and Oh, Jean},
  title     = {Stabilizing reinforcement learning in differentiable multiphysics simulation},
  booktitle = {ICLR},
  year      = {2025},
}

@inproceedings{suh2022,
  author    = {Suh, Hyung Ju and Simchowitz, Max and Zhang, Kaiqing and Tedrake, Russ},
  title     = {Do differentiable simulators give better policy gradients?},
  booktitle = {ICML},
  year      = {2022},
}

@article{zhong2022,
  author    = {Zhong, Yaofeng Desmond and Han, Jiequn and Brikis, Georgia Olympia},
  title     = {Differentiable physics simulations with contacts: Do they have correct gradients w.r.t. position, velocity and control?},
  journal   = {arXiv preprint arXiv:2207.05060},
  year      = {2022},
}

@inproceedings{werling2021nimble,
  author    = {Werling, Keenon and Omens, Dalton and Lee, Jeongseok and Exarchos, Ioannis and Liu, C. Karen},
  title     = {Fast and feature-complete differentiable physics engine for articulated rigid bodies with contact constraints},
  booktitle = {RSS},
  year      = {2021},
}

@article{howell2022dojo,
  author  = {Howell, Taylor A. and {Le Cleac'h}, Simon and Br{\"u}digam, Jan and Chen, Qianzhong and Sun, Jiankai and Kolter, J. Zico and Schwager, Mac and Manchester, Zachary},
  title   = {{Dojo}: A differentiable physics engine for robotics},
  journal = {arXiv preprint arXiv:2203.00806},
  year    = {2022},
}

@article{lelidec2024simple,
  author  = {{Le Lidec}, Quentin and Montaut, Louis and {de Mont-Marin}, Yann and Schramm, Fabian and Carpentier, Justin},
  title   = {End-to-end and highly-efficient differentiable simulation for robotics},
  journal = {arXiv preprint arXiv:2409.07107},
  year    = {2024},
}

@inproceedings{paulus2025diffmjx,
  author    = {Paulus, Anselm and Geist, A. Ren{\'e} and Schumacher, Pierre and Musil, V{\'i}t and Rappenecker, Simon and Martius, Georg},
  title     = {Differentiable simulation of hard contacts with soft gradients for learning and control},
  booktitle = {ICLR},
  year      = {2026},
}

@inproceedings{qiao2021efficient,
  author    = {Qiao, Yi-Ling and Liang, Junbang and Koltun, Vladlen and Lin, Ming C.},
  title     = {Efficient differentiable simulation of articulated bodies},
  booktitle = {ICML},
  year      = {2021},
}

@article{liang2019differentiable,
  title   = {Differentiable cloth simulation for inverse problems},
  author  = {Liang, Junbang and Lin, Ming and Koltun, Vladlen},
  journal = {NeurIPS},
  volume  = {32},
  year    = {2019},
}

@inproceedings{qiao2020scalable,
  author    = {Qiao, Yi-Ling and Liang, Junbang and Koltun, Vladlen and Lin, Ming C.},
  title     = {Scalable differentiable physics for learning and control},
  booktitle = {ICML},
  year      = {2020},
}

@article{degrave2019differentiable,
  author  = {Degrave, Jonas and Hermans, Michiel and Dambre, Joni and Wyffels, Francis},
  title   = {A differentiable physics engine for deep learning in robotics},
  journal = {Frontiers in Neurorobotics},
  year    = {2019},
}

@article{du2021diffpd,
  author  = {Du, Tao and Wu, Kui and Ma, Pingchuan and Wah, Sebastien and Spielberg, Andrew and Rus, Daniela and Matusik, Wojciech},
  title   = {{DiffPD}: Differentiable projective dynamics},
  journal = {ACM Transactions on Graphics},
  year    = {2021},
}

@article{stuyck2023diffxpbd,
  author  = {Stuyck, Tuur and Chen, Hsiao-Yu},
  title   = {{DiffXPBD}: Differentiable position-based simulation of compliant constraint dynamics},
  journal = {Proceedings of the ACM on Computer Graphics and Interactive Techniques},
  year    = {2023},
}

@inproceedings{belbuteperes2018endtoend,
  author    = {{de Avila Belbute-Peres}, Filipe A. and Smith, Kevin A. and Allen, Kelsey R. and Tenenbaum, Joshua B. and Kolter, J. Zico},
  title     = {End-to-end differentiable physics for learning and control},
  booktitle = {NeurIPS},
  year      = {2018},
}

@article{geilinger2020add,
  author  = {Geilinger, Moritz and Hahn, David and Zehnder, Jonas and B{\"a}cher, Moritz and Thomaszewski, Bernhard and Coros, Stelian},
  title   = {{ADD}: Analytically differentiable dynamics for multi-body systems with frictional contact},
  journal = {ACM Transactions on Graphics},
  year    = {2020},
}

@article{heiden2019interactive,
  author  = {Heiden, Eric and Millard, David and Zhang, Hejia and Sukhatme, Gaurav S.},
  title   = {Interactive differentiable simulation},
  journal = {arXiv preprint arXiv:1905.10706},
  year    = {2019},
}

@inproceedings{jatavallabhula2021gradsim,
  author    = {Jatavallabhula, Krishna Murthy and Macklin, Miles and Golemo, Florian and Voleti, Vikram and Petrini, Linda and Weiss, Martin and Considine, Breandan and Parent-Levesque, Jerome and Xie, Kevin and Erleben, Kenny and Paull, Liam and Shkurti, Florian and Nowrouzezahrai, Derek and Fidler, Sanja},
  title     = {{gradSim}: Differentiable simulation for system identification and visuomotor control},
  booktitle = {ICLR},
  year      = {2021},
}

@article{chen2023realtime,
  author  = {Chen, Sirui and Werling, Keenon and Wu, Albert and Liu, C. Karen},
  title   = {Real-time model predictive control and system identification using differentiable simulation},
  journal = {IEEE Robotics and Automation Letters},
  year    = {2023},
}

@article{tracy2022diffpills,
  author  = {Tracy, Kevin and Howell, Taylor A. and Manchester, Zachary},
  title   = {{DiffPills}: Differentiable collision detection for capsules and padded polygons},
  journal = {arXiv preprint arXiv:2207.00202},
  year    = {2022},
}

@inproceedings{tracy2023differentiable,
  author    = {Tracy, Kevin and Howell, Taylor A. and Manchester, Zachary},
  title     = {Differentiable collision detection for a set of convex primitives},
  booktitle = {IEEE ICRA},
  year      = {2023},
}

@inproceedings{montaut2023differentiable,
  author    = {Montaut, Louis and Le Lidec, Quentin and Bambade, Antoine and Petrik, Vladimir and Sivic, Josef and Carpentier, Justin},
  title     = {Differentiable collision detection: A randomized smoothing approach},
  booktitle = {IEEE ICRA},
  year      = {2023},
}

@article{lecleac2023single,
  author  = {{Le Cleac'h}, Simon and Schwager, Mac and Manchester, Zachary and Sindhwani, Vikas and Florence, Pete and Singh, Sumeet},
  title   = {Single-level differentiable contact simulation},
  journal = {IEEE Robotics and Automation Letters},
  year    = {2023},
}

@inproceedings{zhong2023improving,
  author    = {Zhong, Yaofeng Desmond and Han, Jiequn and Dey, Biswadip and Brikis, Georgia Olympia},
  title     = {Improving gradient computation for differentiable physics simulation with contacts},
  booktitle = {L4DC},
  year      = {2023},
}

@inproceedings{strecke2021diffsdfsim,
  title={DiffSDFSim: Differentiable rigid-body dynamics with implicit shapes},
  author={Strecke, Michael and Stueckler, Joerg},
  booktitle={3DV},
  pages={96--105},
  year={2021},
  organization={IEEE}
}

@inproceedings{ma2023learning,
  title={Learning neural constitutive laws from motion observations for generalizable pde dynamics},
  author={Ma, Pingchuan and Chen, Peter Yichen and Deng, Bolei and Tenenbaum, Joshua B and Du, Tao and Gan, Chuang and Matusik, Wojciech},
  booktitle={ICML},
  year={2023},
}

@book{featherstone2008rigid,
  author    = {Featherstone, Roy},
  title     = {Rigid Body Dynamics Algorithms},
  publisher = {Springer},
  address   = {New York},
  year      = {2008}
}

@inproceedings{carpentier2018analytical,
  author    = {Carpentier, Justin and Mansard, Nicolas},
  title     = {Analytical derivatives of rigid body dynamics algorithms},
  booktitle = {RSS},
  year      = {2018}
}

@inproceedings{plancher2022grid,
  author    = {Plancher, Brian and Neuman, Sabrina M. and Ghosal, Radhika and Kuindersma, Scott and Janapa Reddi, Vijay},
  title     = {{GRiD}: {GPU}-accelerated rigid body dynamics with analytical gradients},
  booktitle = {IEEE ICRA},
  year      = {2022}
}

@article{sundaralingam2026curobov2,
  author  = {Sundaralingam, Balakumar and Murali, Adithyavairavan and Birchfield, Stan},
  title   = {{cuRoboV2}: Dynamics-aware motion generation with depth-fused distance fields for high-{DoF} robots},
  journal = {arXiv preprint arXiv:2603.05493},
  year    = {2026},
}

@article{bjelonic2025towards,
  title   = {Towards bridging the gap: Systematic sim-to-real transfer for diverse legged robots},
  author  = {Bjelonic, Filip and Tischhauser, Fabian and Hutter, Marco},
  journal = {The International Journal of Robotics Research},
  year    = {2025},
}

@inproceedings{amos2017optnet,
  author    = {Amos, Brandon and Kolter, J. Zico},
  title     = {{OptNet}: Differentiable optimization as a layer in neural networks},
  booktitle = {ICML},
  year      = {2017},
}

@inproceedings{agrawal2019differentiable,
  author    = {Agrawal, Akshay and Amos, Brandon and Barratt, Shane and Boyd, Stephen and Diamond, Steven and Kolter, J. Zico},
  title     = {Differentiable convex optimization layers},
  booktitle = {NeurIPS},
  year      = {2019},
}

@inproceedings{bai2019deep,
  author    = {Bai, Shaojie and Kolter, J. Zico and Koltun, Vladlen},
  title     = {Deep equilibrium models},
  booktitle = {NeurIPS},
  year      = {2019},
}

@inproceedings{geng2021training,
  author    = {Geng, Zhengyang and Zhang, Xin-Yu and Bai, Shaojie and Wang, Yisen and Lin, Zhouchen},
  title     = {On training implicit models},
  booktitle = {NeurIPS},
  year      = {2021},
}

@inproceedings{fung2022jfb,
  author    = {Fung, Samy Wu and Heaton, Howard and Li, Qiuwei and McKenzie, Daniel and Osher, Stanley and Yin, Wotao},
  title     = {{JFB}: Jacobian-free backpropagation for implicit networks},
  booktitle = {AAAI},
  year      = {2022},
}

@article{el2021implicit,
  author    = {El Ghaoui, Laurent and Gu, Fangda and Travacca, Bertrand and Askari, Armin and Tsai, Alicia},
  title     = {Implicit deep learning},
  journal   = {SIAM Journal on Mathematics of Data Science},
  volume    = {3},
  number    = {3},
  pages     = {930--958},
  year      = {2021},
  publisher = {SIAM},
}

@article{rojas2021differentiable,
  author  = {Rojas, Junior and Sifakis, Eftychios and Kavan, Ladislav},
  title   = {Differentiable implicit soft-body physics},
  journal = {arXiv preprint arXiv:2102.05791},
  year    = {2021},
}

@article{huang2024differentiable,
  author  = {Huang, Zizhou and Tozoni, Davi Colli and Gjoka, Arvi and Ferguson, Zachary and Schneider, Teseo and Panozzo, Daniele and Zorin, Denis},
  title   = {Differentiable solver for time-dependent deformation problems with contact},
  journal = {ACM Transactions on Graphics},
  year    = {2024},
}

@article{mcnamara2004fluid,
  title={Fluid control using the adjoint method},
  author={McNamara, Antoine and Treuille, Adrien and Popovi{\'c}, Zoran and Stam, Jos},
  journal={ACM Transactions On Graphics (TOG)},
  volume={23},
  number={3},
  pages={449--456},
  year={2004}
}

\clearpage
\appendix

\section{Extended Background}

\subsection{Notation}
\label{sec:notation}

\textbf{Shape notation.}
For one world, $n_q$, $n_v$, $n_u$, and $n_c$ denote the dimensions for generalized-position coordinates, degrees of freedom, controls, and assembled constraint rows.
Ball and free joints store orientations as quaternions, so $n_q\geq n_v$.
Table~\ref{tab:notation} collects notation used in this paper.

\begin{table}[H]
\centering
\setlength{\tabcolsep}{2.5pt}
\renewcommand{\arraystretch}{1.12}
\begin{tabular}{@{}p{0.16\linewidth}>{\centering\arraybackslash}p{0.11\linewidth}>{\raggedright\arraybackslash}p{0.40\linewidth}@{\hspace{12pt}}p{0.25\linewidth}@{}}
\toprule
\textbf{Symbol} & \textbf{Shape} & \textbf{Meaning} & \textbf{MJWarp term} \\
\midrule
$\bm{q}$ & $n_q$ & generalized position & \texttt{qpos} \\
$\bm{v}$ & $n_v$ & generalized velocity & \texttt{qvel} \\
$\dot{\bm{v}}^{*}$ & $n_v$ & converged generalized acceleration & \texttt{qacc} \\
$\bm{u}$ & $n_u$ & control & \texttt{ctrl} \\
$\Theta$ & varies & model parameters & \texttt{Model} fields \\
$h$ & scalar & time step & \texttt{opt.timestep} \\
\midrule
$M(\bm{q})$ & $n_v\!\times\!n_v$ & inertia matrix in joint space & \texttt{M} \\
$\bm{c}(\bm{q},\bm{v})$ & $n_v$ & bias force from Coriolis, centrifugal, and gravitational effects & \texttt{qfrc\_bias} \\
$\bm{\tau}(\bm{q},\bm{v},\bm{u})$ & $n_v$ & applied force from passive, actuation, and external sources & \makecell[tl]{\texttt{qfrc\_passive} $+$\\\texttt{qfrc\_actuator} $+$\\\texttt{qfrc\_applied}} \\
$\bm{\tau}-\bm{c}$ & $n_v$ & net unconstrained smooth force & \texttt{qfrc\_smooth} \\
$J(\bm{q})$ & $n_c\!\times\!n_v$ & constraint Jacobian & \texttt{efc.J} \\
$\bm{r}(\bm{q})$ & $n_c$ & positional constraint residual & \texttt{efc.pos} $-$ \texttt{efc.margin} \\
$\bm{f}$ & $n_c$ & constraint force in constraint space & \texttt{efc.force} \\
$J^{\top}\bm{f}$ & $n_v$ & constraint force in joint space & \texttt{qfrc\_constraint} \\
\midrule
$\bm{a}_{\mathrm{ref}}$ & $n_c$ & reference pseudo-acceleration for constraint stabilization & \texttt{efc.aref} \\
$\bm{y}=J\dot{\bm{v}}^{*}-\bm{a}_{\mathrm{ref}}$ & $n_c$ & constraint-space acceleration relative to the reference & \texttt{Jaref} \\
$s(\bm{y})$ & scalar & convex soft-constraint penalty & \texttt{\_eval\_constraint}$(\cdot)$ \\
$d_i(r_i)$ & scalar & constraint impedance & model \texttt{solimp} arrays \\
$k_i,b_i$ & scalar & stabilization stiffness and damping & model \texttt{solref} arrays \\
$\hat{A}_{ii}$ & scalar & fixed approximation of the Delassus diagonal entry $(JM^{-1}J^{\top})_{ii}$ & \makecell[tl]{model \texttt{*\_invweight0}\\arrays} \\
$R$ & $n_c\!\times\!n_c$ & diagonal regularizer & inverse of \texttt{efc.D} \\
$D=R^{-1}$ & $n_c\!\times\!n_c$ & constraint mass & \texttt{efc.D} \\
$G=\nabla^2s(\bm{y})$ & $n_c\!\times\!n_c$ & Hessian of the constraint penalty on the converged zones & \makecell[tl]{\texttt{efc.state}, \texttt{efc.D},\\\texttt{ctx.cone\_coef},\\\texttt{ctx.cone\_weight}} \\
$H=M+J^{\top}GJ$ & $n_v\!\times\!n_v$ & Newton solver's Hessian & \texttt{SolverContext.h} \\
$D_{\mathrm{smooth}}$ & $n_v\!\times\!n_v$ & velocity Jacobian $\partial(\bm{\tau}-\bm{c})/\partial\bm{v}$ & \makecell[tl]{\texttt{deriv\_smooth\_vel}$(\cdot)$,\\\texttt{deriv\_rne\_vel}$(\cdot)$} \\
$\lambda$ & $n_v$ & backward multiplier satisfying $H\lambda=\bar{\dot{\bm{v}}}^{*}$ & \texttt{ctx.search} \\
\bottomrule
\end{tabular}
\caption{Notation used throughout the paper and the corresponding MJWarp terms.}
\label{tab:notation}
\end{table}

\clearpage
\subsection{MuJoCo constraint model}
\label{sec:constraint-model}

MuJoCo uses a continuous-time formulation defined in terms of accelerations and forces.
Its contact model drops strict complementarity and replaces it with a convex soft-constraint penalty.
This yields well-defined continuous-time dynamics, whereas hard Coulomb friction can be ill-posed such as in the Painlev\'e paradox~\citep{moreau1988unilateral}.

Let $\bm{y}=J\bm{x}-\bm{a}_{\mathrm{ref}}$ denote the constraint acceleration residual.
For a scalar constraint with positional residual $r_i(\bm{q})$, the reference acceleration uses spring-damper stabilization :
\begin{equation}
(\bm{a}_{\mathrm{ref}})_i=-b_i(J\bm{v})_i-d_i(r_i)k_i r_i,
\label{eq:reference-acceleration}
\end{equation}
where \texttt{solref} sets stiffness $k_i$ and damping $b_i$, and \texttt{solimp} sets the residual-dependent impedance $d_i(r_i)\in(0,1)$, which determines constraint strength.
For connect and weld equality constraints, $\bm{a}_{\mathrm{ref}}$ also includes a $\dot{J}\bm{v}$ term, which we omit here.
The penalty decomposes into one cost for each scalar row and one coupled block for each elliptic contact :
\begin{equation}
s(\bm{y})=\sum_{\text{scalar rows }i}s_i(y_i)
+\sum_{\text{elliptic contacts }c}s_c(\bm{y}_c).
\label{eq:penalty-decomposition}
\end{equation}
For scalar row $i$, the selected constraint state determines the cost :
\begin{equation}
\hspace{-1.5em}
s_i(y_i)=
\begin{cases}
0,
& \text{inactive zone (\texttt{SATISFIED})},\\
\tfrac12 D_i y_i^2,
& \text{quadratic zone (\texttt{QUADRATIC})},\\
\eta_i\lvert y_i\rvert-\tfrac12 R_i\eta_i^2,
& \begin{aligned}
&\text{saturated zone}\\
&(\texttt{LINEARNEG}\text{ if }y_i\leq-R_i\eta_i,\ \texttt{LINEARPOS}\text{ if }y_i\geq R_i\eta_i),
\end{aligned}
\end{cases}
\label{eq:scalar-penalty}
\end{equation}
where $R_i>0$ is the diagonal row regularizer, $D_i=R_i^{-1}$ is the constraint mass, and $\eta_i$ is the friction loss force bound.
The quadratic and saturated zones form a Huber penalty whose value and slope are continuous at $\lvert y_i\rvert=R_i\eta_i$.
The diagonal regularizer $R_i$ is given by :
\begin{equation}
R_i=\frac{1-d_i(r_i)}{d_i(r_i)}\,\hat{A}_{ii},
\qquad
\hat{A}_{ii}\approx A_{ii}(\bm{q})=\left(JM^{-1}J^{\top}\right)_{ii},
\label{eq:constraint-regularizer}
\end{equation}
where $A(\bm{q})$ is the Delassus operator and $\hat{A}_{ii}$ is a position-independent approximation of its $i$th diagonal entry based on inertial quantities precomputed at \texttt{qpos0}.
In practice, $R_i$ is clamped from below by a small constant $\varepsilon>0$ for numerical stability.

For a contact of dimension $n_{\mathrm{cone}}=\texttt{condim}$, let $\bm{f}$ denote its force and $\mu_j$ its friction coefficients.
MuJoCo models the contact friction cone $\mathcal{K}$ as either elliptic or pyramidal :
\begin{align}
\mathcal{K}
&=\left\{\bm{f}\in\mathbb{R}^{n_{\mathrm{cone}}}: f_1\geq0,\;
f_1^2\geq\textstyle\sum_{i=2}^{n_{\mathrm{cone}}}f_i^2/\mu_{i-1}^2\right\},
&& (\texttt{elliptic}),
\label{eq:elliptic-cone}\\
\mathcal{K}
&=\left\{\bm{f}\in\mathbb{R}^{2(n_{\mathrm{cone}}-1)}:f_i\geq0\ \text{for all }i\right\},
&& (\texttt{pyramidal}).
\label{eq:pyramidal-cone}
\end{align}
The edge weights of a pyramidal cone are independent nonnegative variables, so its penalty is a sum of scalar costs rather than a coupled block.
For elliptic cones, the first three components of $\bm{f}$ are forces along the contact-frame axes, with $f_1$ normal and $f_2,f_3$ tangential.
An elliptic cone constrains its $n_{\mathrm{cone}}$ force components jointly, so the corresponding entries of $\bm{y}$ contribute one block cost $s_c(\bm{y}_c)$.
Define the impedance-scaled normal coefficient $\mu=\mu_1/\sqrt{\texttt{impratio}}$, normal coordinate $N=\mu y_1$, and tangential magnitude $T=(\sum_{j=2}^{n_{\mathrm{cone}}}\mu_{j-1}^2y_j^2)^{1/2}$.
The coupled cost for an elliptic cone is :
\begin{equation}
s_c(\bm{y}_c)=
\begin{cases}
0,
& N\geq\mu T,\quad \text{top zone (\texttt{SATISFIED})},\\[2pt]
\tfrac12\textstyle\sum_{i=1}^{n_{\mathrm{cone}}}D_i y_i^2,
& \mu N+T\leq0,\quad \text{bottom zone (\texttt{QUADRATIC})},\\[2pt]
\dfrac{D_1}{2\mu^2(1+\mu^2)}(\mu T-N)^2,
& \text{otherwise, middle zone (\texttt{CONE})},
\end{cases}
\label{eq:elliptic-penalty}
\end{equation}
where $D_1$ is the constraint mass in the normal direction.
Since $T\geq0$, the condition $\mu T-N=0$ defines the zero-cost boundary ray, and the middle zone term is a weighted squared Euclidean distance to this ray.

\begin{figure}[!t]
  \centering
  \includegraphics[width=\linewidth]{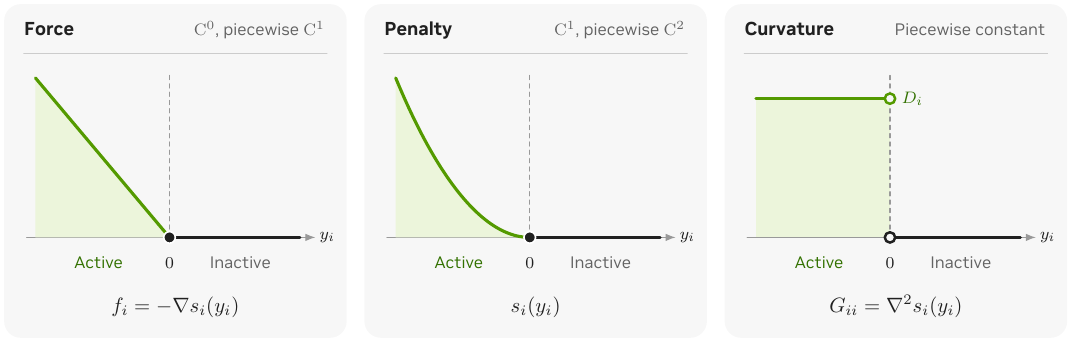}
  \caption{\textbf{Differentiability of the contact penalty.}
  The force is the negative gradient of the penalty.
  Both are continuous across the activation boundary, and the force is differentiable within each zone.
  The discontinuity in curvature corresponds to a change in the slope of the contact force.}
  \label{fig:contact-penalty}
\end{figure}

At each solver iteration, the constraint states of the scalar rows and elliptic cone blocks are updated and used to assemble the block-diagonal Hessian of the constraint penalty $\nabla^2s(\bm{y})\succeq0$ :
\begin{equation}
\nabla^2s(\bm{y})=
\begin{cases}
0,
& \text{for (\texttt{SATISFIED}, \texttt{LINEARNEG}, \texttt{LINEARPOS})},\\[2pt]
D_i,
& \text{for (\texttt{QUADRATIC}), row $i$},\\[2pt]
\nabla^2s_c(\bm{y}_c),
& \text{for (\texttt{CONE}), elliptic cone block $c$}.
\end{cases}
\label{eq:penalty-hessian}
\end{equation}
The saturated \texttt{LINEARNEG} and \texttt{LINEARPOS} costs are affine and thus have zero curvature.
The constraint solver implements exact Newton's method and analytically computes the solver Hessian :
\begin{equation}
H=\nabla_{\bm{x}}^2C=M+J^{\top}\nabla^2s(\bm{y})J\succ0.
\label{eq:hessian}
\end{equation}
Because $H$ is symmetric positive definite, the solver uses a Cholesky factorization of $H$ to efficiently get each Newton search direction.
A scalar row has curvature $D_i$ in the \texttt{QUADRATIC} state and zero curvature in an inactive or saturated state, so $\nabla^2s$ can jump even though $s$ and $\nabla s$ remain continuous across zone boundaries.
Thus $s$ is globally $\mathrm{C}^1$ and piecewise $\mathrm{C}^2$, as illustrated in Figure~\ref{fig:contact-penalty}.
The solver returns the converged Newton iterate as the acceleration $\dot{\bm{v}}^{*}$ for forward dynamics to advance the simulation state.

\clearpage
\subsection{Recursive Newton-Euler derivatives}
\label{sec:rne-q-derivative}

For acceleration $\bm{x}$, the Recursive Newton-Euler (RNE) algorithm computes the generalized force $\operatorname{RNE}=M(\bm{q})\bm{x}+\bm{c}(\bm{q},\bm{v})$.
We refer the reader to \citet{carpentier2018analytical} for an in-depth derivation of analytic Jacobians for RNE.
Computing its full Jacobians~\citep{plancher2022grid} or VJPs~\citep{sundaralingam2026curobov2} can also be efficiently parallelized on GPUs.

Let $\mathcal{A}_b$ index the degrees of freedom along the path from the root of the kinematic tree to body $b$ and $\mathcal{T}_i=\{b:i\in\mathcal{A}_b\}$ denote the subtree associated with degree of freedom $i$.
Spatial quantities are expressed in a world-aligned frame centered at the tree's center of mass.
For body $b$ with spatial inertia $I_b\in\mathbb{R}^{6\times6}$, spatial velocity $\bm{\nu}_b\in\mathbb{R}^{6}$, and spatial acceleration $\bm{a}_b\in\mathbb{R}^{6}$, the spatial force is $\bm{w}_b=I_b\bm{a}_b+\bm{\nu}_b\times^{*}(I_b\bm{\nu}_b)\in\mathbb{R}^{6}$, where $\times^{*}$ denotes the spatial force cross product~\citep{featherstone2008rigid}.
The spatial velocity is $\bm{\nu}_b=\bm{\nu}_{\mathrm{parent}(b)}+\sum_{i\in\mathrm{dofs}(b)}\bm{S}_i v_i$, where $\bm{S}_i\in\mathbb{R}^{6}$ is the corresponding motion axis.
RNE then sums the spatial forces over each subtree $\mathcal{T}_i$ and projects the sum onto $\bm{S}_i$ :
\begin{equation}
\operatorname{RNE}_i
=\left[M(\bm{q})\bm{x}+\bm{c}(\bm{q},\bm{v})\right]_i
=\bm{S}_i^{\top}\overbrace{\sum_{b\in\mathcal{T}_i}\bm{w}_b}^{\text{sum}}.
\label{eq:rne-projection}
\end{equation}
Contracting with $\lambda$ and exchanging the order of summation gives :
\begin{equation}
\lambda^{\top}\operatorname{RNE}
=\sum_i\lambda_i\bm{S}_i^{\top}\sum_{b\in\mathcal{T}_i}\bm{w}_b
=\sum_b\underbrace{\Bigl(\sum_{i\in\mathcal{A}_b}\overbrace{\lambda_i\bm{S}_i}^{\text{broadcast}}\Bigr)^{\!\top}}_{\adj{\bm{w}}_b^{\top}}\bm{w}_b,
\label{eq:rne-force-seed}
\end{equation}
where $\adj{\bm{w}}_b=(\partial\operatorname{RNE}/\partial\bm{w}_b)^{\top}\lambda$ is the force cotangent obtained by broadcasting $\lambda_i\bm{S}_i$ over each subtree $\mathcal{T}_i$.
Let $\phi_b(\bm{\xi}_b)=\adj{\bm{w}}_b^{\top}\bm{w}_b$ with $\bm{\xi}_b=(\adj{\bm{w}}_b,\bm{\iota}_b,\bm{\nu}_b,\bm{a}_b)$, where $\bm{\iota}_b\in\mathbb{R}^{10}$ stores the ten independent coefficients of the spatial inertia matrix $I_b$.
At $\bm{x}=\dot{\bm{v}}^{*}$, contracting the inertial and bias forces with $\lambda$ gives $\phi_d$ from Section~\ref{sec:vjp}.
Equation~\ref{eq:rne-force-seed} expresses that contraction as a sum over bodies, $\phi_d=\sum_b\phi_b(\bm{\xi}_b)$.
Differentiating with respect to $\bm{q}$ gives the position VJP of RNE :
\begin{equation}
\left(\frac{\partial\phi_d}{\partial\bm{q}}\right)^{\!\top}
=\left(\frac{\partial\operatorname{RNE}}{\partial\bm{q}}\right)^{\!\top}\lambda
=\left[\frac{\partial}{\partial\bm{q}}\sum_b\adj{\bm{w}}_b^{\top}\bm{w}_b\right]^{\!\top}
=\sum_b\left(\frac{\partial\phi_b}{\partial\bm{q}}\right)^{\!\top}.
\label{eq:rne-position-vjp}
\end{equation}
We can then compute this VJP by applying Equation~\ref{eq:vjp-scatter-diff} to the sum over bodies :
\begin{equation}
\left(\frac{\partial\phi_d}{\partial\bm{q}}\right)^{\!\top}
=\Biggl[\,\frac{\partial}{\partial\bm{q}}\sum_b\phi_b\bigl(
\underbrace{\vphantom{\left(\frac{\partial\phi_b}{\mathstrut\partial\bm{\xi}_b}\right)^{\!\top}}
\adj{\bm{w}}_b,\bm{\iota}_b,\bm{\nu}_b,\bm{a}_b}_{\text{\strut gather}}
\bigr)\,\Biggr]^{\!\top}
=\sum_b\left(\frac{\partial\bm{\xi}_b}{\mathstrut\partial\bm{q}}\right)^{\!\top}
\underbrace{\left(\frac{\partial\phi_b}{\mathstrut\partial\bm{\xi}_b}\right)^{\!\top}}_{\text{\strut dif\mbox{f}}}
=\sum_b\underbrace{\left(\frac{\partial\bm{\xi}_b}{\mathstrut\partial\bm{q}}\right)^{\!\top}\adj{\bm{\xi}}_b}_{\text{\strut scatter}}.
\label{eq:rne-identity}
\end{equation}
In reverse mode, sums become broadcasts and broadcasts become sums.
The \texttt{gather} stage reverses each subtree force sum in Equation~\ref{eq:rne-projection} by broadcasting its cotangent over the subtree.
In \texttt{diff}, autodiff computes $\adj{\bm{\xi}}_b$ from $\phi_b$ independently for each body.
Then \texttt{scatter} reverses the parent-to-child motion broadcast by summing the per-body position VJPs in Equation~\ref{eq:rne-identity}.
We use custom VJPs for both tree sweeps because autodiff does not replay dynamic loops to recover intermediate values.
Setting velocity and gravity to zero eliminates the bias forces $\bm{c}$, reducing RNE to $M(\bm{q})\bm{w}$ for fixed $\bm{x}=\bm{w}$.
Thus, we can use the RNE reverse pass to help compute the position cotangent $\adj{\bm{q}}_{\lambda}$ in Section~\ref{sec:vjp-position}, without explicitly forming $\partial M/\partial\bm{q}$ or differentiating through CRB.

\clearpage
\section{Method: Deriving Step-Input Cotangents\texorpdfstring{ $\overline{\bm{\theta}}_{\lambda}$}{}}
\label{sec:vjp-cotangents}
\subsection{Velocity}
\label{sec:vjp-velocity}

To obtain the velocity cotangent from Equation~\ref{eq:vjp-residual}, we differentiate with respect to $\bm{v}$.
Since $M(\bm{q})$ and $J(\bm{q})$ are independent of $\bm{v}$, the inertial term vanishes and the constraint term depends on velocity only through $\bm{y}$.
Define $D_{\mathrm{smooth}}=\partial(\bm{\tau}-\bm{c})/\partial\bm{v}$ and damping matrix $B=\operatorname{diag}(b_1,\ldots,b_{n_c})$.
Differentiating Equation~\ref{eq:reference-acceleration} in Appendix~\ref{sec:constraint-model} yields $\partial\bm{a}_{\mathrm{ref}}/\partial\bm{v}=-BJ$.
By the chain rule :
\begin{equation}
\frac{\partial\bm{y}}{\partial\bm{v}}
=\underbrace{\frac{\partial(J\dot{\bm{v}}^{*})}{\partial\bm{v}}}_{=\,0}
-\frac{\partial\bm{a}_{\mathrm{ref}}}{\partial\bm{v}}=BJ,
\qquad
\frac{\partial\left[J^{\top}\nabla s(\bm{y})\right]}{\partial\bm{v}}
=J^{\top}\frac{\partial(\nabla s)}{\partial\bm{y}}\frac{\partial\bm{y}}{\partial\bm{v}}
=J^{\top}\nabla^2s(\bm{y})BJ.
\label{eq:velocity-constraint-chain}
\end{equation}
For connect and weld equality constraints, $-\partial\bm{a}_{\mathrm{ref}}/\partial\bm{v}$ has an additional term from $\partial(\dot{J}\bm{v})/\partial\bm{v}$, which we omit here for brevity; see Appendix~\ref{sec:constraint-model}.

Each constraint block $c$ has Jacobian $J_c$, damping $B_c$, acceleration residual $\bm{y}_c$, and penalty $s_c$.
The \texttt{gather} stage assembles $\bm{\xi}_c=(J_c\lambda,\bm{y}_c)$ for the scalar contraction $\phi_c(\bm{\xi}_c)=(J_c\lambda)^{\top}\nabla s_c(\bm{y}_c)$.
In the \texttt{diff} stage, autodiff computes $\adj{\bm{y}}_c=(\partial\phi_c/\partial\bm{y}_c)^{\top}=\nabla^2 s_c(\bm{y}_c)J_c\lambda$.
Applying Equation~\ref{eq:vjp-scatter-diff} to each constraint block :
\begin{align}
\adj{\bm{v}}_{\lambda}
&=-\Biggl[\,-D_{\mathrm{smooth}}
+\frac{\partial\left[J^{\top}\nabla s(\bm{y})\right]}{\partial\bm{v}}\,\Biggr]^{\!\top}\lambda
=D_{\mathrm{smooth}}^{\top}\lambda
-\sum_c\left(\frac{\partial\phi_c}{\partial\bm{v}}\right)^{\!\top},
\label{eq:velocity-vjp}\\
\left(\frac{\partial\phi_c}{\partial\bm{v}}\right)^{\!\top}
&=\Biggl[\,\frac{\partial}{\partial\bm{v}}\phi_c\bigl(
\underbrace{\vphantom{\left(\frac{\partial\phi_c}{\mathstrut\partial\bm{y}_c}\right)^{\!\top}}J_c\lambda,\bm{y}_c(\bm{v})}_{\text{\strut gather}}
\bigr)\,\Biggr]^{\!\top}
=\left(\frac{\partial\bm{y}_c}{\mathstrut\partial\bm{v}}\right)^{\!\top}
\underbrace{\left(\frac{\partial\phi_c}{\mathstrut\partial\bm{y}_c}\right)^{\!\top}}_{\text{\strut dif\mbox{f}}}
=\underbrace{\vphantom{\left(\frac{\partial\phi_c}{\mathstrut\partial\bm{y}_c}\right)^{\!\top}}
J_c^{\top}\bigl(B_c\adj{\bm{y}}_c\bigr)}_{\text{\strut scatter}} ,
\label{eq:velocity-vjp-scatter}
\end{align}
where the last equality follows from transposing Equation~\ref{eq:velocity-constraint-chain} with diagonal matrix $B_c=B_c^{\top}$.
We compute both terms in Equation~\ref{eq:velocity-vjp} without explicitly assembling the smooth force Jacobian $D_{\mathrm{smooth}}$ or the constraint penalty Hessian $\nabla^2 s(\bm{y})$.
As MuJoCo already implements functions to compute analytic velocity Jacobians for smooth forces, we will skip a detailed \texttt{gather}-- \texttt{diff}--\texttt{scatter} derivation of $D_{\mathrm{smooth}}^{\top}\lambda$.
For efficiency, we evaluate that contraction using local force VJPs for $\bm{\tau}$ and the RNE reverse pass for $\bm{c}$ discussed in Section~\ref{sec:vjp-position}.

\clearpage
\subsection{Position}
\label{sec:vjp-position}

Since $M$, $\bm{\tau}-\bm{c}$, and $J^{\top}\nabla s(\bm{y})$ all depend on $\bm{q}$, we must differentiate all three terms in Equation~\ref{eq:vjp-residual} to obtain the position cotangent.
For each constraint block $c$, we again consider the scalar contraction $\phi_c(\bm{\xi}_c)=(J_c\lambda)^{\top}\nabla s_c(\bm{y}_c)$ from Section~\ref{sec:vjp-velocity}.
The penalty $s$ (Equations~\ref{eq:scalar-penalty} and~\ref{eq:elliptic-penalty} in Appendix~\ref{sec:constraint-model}) depends on $\bm{q}$ through both the acceleration residual $\bm{y}_c$ and the constraint mass $D_i=R_i^{-1}$, which is a function of the positional residual $\bm{r}_c(\bm{q})$ (Equation~\ref{eq:constraint-regularizer} in Appendix~\ref{sec:constraint-model}).
By the chain rule :
\begin{equation}
\frac{\partial\nabla s_c}{\partial\bm{q}}
=\nabla^2 s_c\frac{\partial\bm{y}_c}{\partial\bm{q}}
+\frac{\partial\nabla s_c}{\partial\bm{r}_c}
\frac{\partial\bm{r}_c}{\partial\bm{q}}.
\label{eq:position-chain}
\end{equation}
The reference acceleration $(\bm{a}_{\mathrm{ref}})_c$ (Equation~\ref{eq:reference-acceleration} in Appendix~\ref{sec:constraint-model}) depends on the projected velocity $J_c(\bm{q})\bm{v}$ and the positional residual $\bm{r}_c(\bm{q})$.
Thus, $\bm{y}_c$ depends on $\bm{q}$ through $J_c\dot{\bm{v}}^{*}$, $J_c\bm{v}$, and $\bm{r}_c$.
Expanding $\partial\bm{y}_c/\partial\bm{q}$ by the chain rule :
\begin{equation}
\frac{\partial\bm{y}_c}{\partial\bm{q}}
=\frac{\partial(J_c\dot{\bm{v}}^{*})}{\partial\bm{q}}
-\frac{\partial(\bm{a}_{\mathrm{ref}})_c}{\partial\bm{q}},
\qquad
\frac{\partial(\bm{a}_{\mathrm{ref}})_c}{\partial\bm{q}}
=-B_c\frac{\partial(J_c\bm{v})}{\partial\bm{q}}
+\frac{\partial(\bm{a}_{\mathrm{ref}})_c}{\partial\bm{r}_c}
\frac{\partial\bm{r}_c}{\partial\bm{q}}.
\label{eq:position-penalty-chain}
\end{equation}

Differentiating $\phi_c$ by the product rule and substituting in Equations~\ref{eq:position-chain} and~\ref{eq:position-penalty-chain} gives :
\begin{align}
\left(\frac{\partial\phi_c}{\partial\bm{q}}\right)^{\!\top}
&=\left(\frac{\partial(J_c\lambda)}{\partial\bm{q}}\right)^{\!\top}\nabla s_c
+\left(\frac{\partial\nabla s_c}{\partial\bm{q}}\right)^{\!\top}J_c\lambda
&& \textrm{\small product rule}
\label{eq:position-product}\\
&=\left(\frac{\partial(J_c\lambda)}{\partial\bm{q}}\right)^{\!\top}\nabla s_c
+\Biggl[
\nabla^2 s_c\frac{\partial\bm{y}_c}{\partial\bm{q}}
+\frac{\partial\nabla s_c}{\partial\bm{r}_c}\frac{\partial\bm{r}_c}{\partial\bm{q}}
\Biggr]^{\!\top}J_c\lambda
&& \textrm{\small by~(\ref{eq:position-chain})}
\label{eq:position-penalty-substitution}\\
&=\left(\frac{\partial(J_c\lambda)}{\partial\bm{q}}\right)^{\!\top}\nabla s_c
+\left(\frac{\partial\bm{y}_c}{\partial\bm{q}}\right)^{\!\top}
\underbrace{(\nabla^2 s_c)^{\top}J_c\lambda}_{\adj{\bm{y}}_c}
+\left(\frac{\partial\bm{r}_c}{\partial\bm{q}}\right)^{\!\top}
\left(\frac{\partial\nabla s_c}{\partial\bm{r}_c}\right)^{\!\top}J_c\lambda
&& \textrm{\small transpose}
\label{eq:position-penalty-vjp}\\
&=\left(\frac{\partial(J_c\lambda)}{\partial\bm{q}}\right)^{\!\top}\nabla s_c
+\Biggl[
\frac{\partial(J_c\dot{\bm{v}}^{*})}{\partial\bm{q}}
+B_c\frac{\partial(J_c\bm{v})}{\partial\bm{q}}
-\frac{\partial(\bm{a}_{\mathrm{ref}})_c}{\partial\bm{r}_c}
\frac{\partial\bm{r}_c}{\partial\bm{q}}
\Biggr]^{\!\top}\adj{\bm{y}}_c\notag\\
&\quad+\left(\frac{\partial\bm{r}_c}{\partial\bm{q}}\right)^{\!\top}
\left(\frac{\partial\nabla s_c}{\partial\bm{r}_c}\right)^{\!\top}J_c\lambda
&& \textrm{\small by~(\ref{eq:position-penalty-chain})}
\label{eq:position-y-substitution}\\
&=\left(\frac{\partial(J_c\lambda)}{\partial\bm{q}}\right)^{\!\top}\nabla s_c
+\left(\frac{\partial(J_c\dot{\bm{v}}^{*})}{\partial\bm{q}}\right)^{\!\top}\adj{\bm{y}}_c
+\left(\frac{\partial(J_c\bm{v})}{\partial\bm{q}}\right)^{\!\top}B_c\adj{\bm{y}}_c\notag\\
&\quad-\left(\frac{\partial\bm{r}_c}{\partial\bm{q}}\right)^{\!\top}
\left(\frac{\partial(\bm{a}_{\mathrm{ref}})_c}{\partial\bm{r}_c}\right)^{\!\top}\adj{\bm{y}}_c
+\left(\frac{\partial\bm{r}_c}{\partial\bm{q}}\right)^{\!\top}
\left(\frac{\partial\nabla s_c}{\partial\bm{r}_c}\right)^{\!\top}J_c\lambda
&& \textrm{\small transpose}
\label{eq:position-y-transpose}\\
&=\left(\frac{\partial(J_c\lambda)}{\partial\bm{q}}\right)^{\!\top}
\underbrace{\vphantom{\adj{\bm{y}}_c}\nabla s_c}_{\overline{J_c\lambda}}
\;+\;\left(\frac{\partial(J_c\bm{v})}{\partial\bm{q}}\right)^{\!\top}
\underbrace{B_c\adj{\bm{y}}_c}_{\overline{J_c\bm{v}}}
\;+\;\left(\frac{\partial(J_c\dot{\bm{v}}^{*})}{\partial\bm{q}}\right)^{\!\top}
\underbrace{\adj{\bm{y}}_c}_{\overline{J_c\dot{\bm{v}}^{*}}}\notag\\
&\quad+\left(\frac{\partial\bm{r}_c}{\partial\bm{q}}\right)^{\!\top}
\underbrace{\Biggl[
\left(\frac{\partial\nabla s_c}{\partial\bm{r}_c}\right)^{\!\top}J_c\lambda
-\left(\frac{\partial(\bm{a}_{\mathrm{ref}})_c}{\partial\bm{r}_c}\right)^{\!\top}\adj{\bm{y}}_c
\Biggr]}_{\adj{\bm{r}}_c}
&& \textrm{\small collect terms}
\label{eq:position-diff}\\
&=\Bigl(\frac{\partial(J_c\lambda)}{\partial\bm{q}}\Bigr)^{\!\top}\overline{J_c\lambda}
+\Bigl(\frac{\partial(J_c\bm{v})}{\partial\bm{q}}\Bigr)^{\!\top}\overline{J_c\bm{v}}
+\Bigl(\frac{\partial(J_c\dot{\bm{v}}^{*})}{\partial\bm{q}}\Bigr)^{\!\top}\overline{J_c\dot{\bm{v}}^{*}}
+\Bigl(\frac{\partial\bm{r}_c}{\partial\bm{q}}\Bigr)^{\!\top}\adj{\bm{r}}_c.
&& \textrm{\small VJPs}
\label{eq:position-scatter}
\end{align}

Since the Hessian $\nabla^2 s_c$ is symmetric, $\adj{\bm{y}}_c=(\nabla^2 s_c)^{\top}J_c\lambda=\nabla^2 s_c J_c\lambda$, which is the cotangent from Section~\ref{sec:vjp-velocity}.
Differentiating $\phi_c=(J_c\lambda)^{\top}\nabla s_c$ with respect to $J_c\lambda$ gives $\overline{J_c\lambda}=\nabla s_c$.
Using $\partial(\bm{a}_{\mathrm{ref}})_c/\partial(J_c\bm{v})=-B_c$ from the second identity in Equation~\ref{eq:position-penalty-chain}, we obtain $\overline{J_c\bm{v}}=(-B_c)^{\top}(-\adj{\bm{y}}_c)=B_c\adj{\bm{y}}_c$ since $B_c$ is diagonal.
From the first identity in Equation~\ref{eq:position-penalty-chain}, $\overline{J_c\dot{\bm{v}}^{*}}=\adj{\bm{y}}_c$ and $\overline{(\bm{a}_{\mathrm{ref}})_c}=-\adj{\bm{y}}_c$.
In Equation~\ref{eq:position-diff}, $\adj{\bm{r}}_c$ has two terms because both the constraint mass $D_i$ in $\nabla s_c$ and the reference acceleration $(\bm{a}_{\mathrm{ref}})_c$ in $\bm{y}_c$ depend on $\bm{r}_c$.
This derivation identifies the intermediate quantities needed to differentiate each constraint block independently.

Thus, we can evaluate the corresponding constraint VJPs without explicitly assembling the Jacobians in Equations~\ref{eq:position-chain}--\ref{eq:position-scatter}.
After \texttt{gather} provides $\bm{\xi}_c=\bigl[J_c\lambda\,;\,J_c\bm{v}\,;\,J_c\dot{\bm{v}}^{*}\,;\,\bm{r}_c\bigr]$, the \texttt{diff} stage computes the cotangents $\adj{\bm{\xi}}_c$ using autodiff and local analytic derivatives.
The \texttt{scatter} stage propagates the cotangents $\adj{\bm{\xi}}_c$ through the four VJPs in Equation~\ref{eq:position-scatter} and sums the results to obtain $(\partial\phi_c/\partial\bm{q})^{\top}$.

For the position cotangent, the first three VJPs in Equation~\ref{eq:position-scatter} require differentiating $J_c$ with respect to $\bm{q}$.
In contrast, we can compute the velocity cotangent in Section~\ref{sec:vjp-velocity} by treating $J_c$ as a constant since it is independent of $\bm{v}$.
In the case of contact constraints, \texttt{gather} reuses the dynamic loops that traverse the kinematic tree during forward Jacobian assembly to evaluate the three products with $J_c$.
The \texttt{diff} stage uses autodiff to compute the local VJPs of the contact force law and the projections into the contact frame.
The \texttt{scatter} stage replays narrowphase collision detection with the discrete collision witnesses held fixed, and uses autodiff to propagate the cotangents of the contact distance, point, and frame to the geometry poses.
Then \texttt{scatter} can use custom analytic derivatives to reverse the kinematic tree recursions and compute the VJPs with respect to generalized position $\bm{q}$.

To compute $\adj{\bm{q}}_\lambda$, we group the inertial force $M\dot{\bm{v}}^{*}$ and bias force $\bm{c}$ to evaluate their position VJP together.
Combining Equation~\ref{eq:vjp-residual} with the constraint VJPs in Equation~\ref{eq:position-scatter} and expressing them in the \texttt{gather}--\texttt{diff}--\texttt{scatter} form of Equation~\ref{eq:vjp-scatter-diff} yields :
\begin{align}
\adj{\bm{q}}_{\lambda}
&=\underbrace{\vphantom{\sum_c}\left(\frac{\partial\bm{\tau}}{\partial\bm{q}}\right)^{\!\top}\lambda}_{\text{\strut applied force}}
-\underbrace{\vphantom{\sum_c}\left(\frac{\partial(M\dot{\bm{v}}^{*}+\bm{c})}{\partial\bm{q}}\right)^{\!\top}\lambda}_{\text{\strut inertial + bias forces}}
-\sum_c\left(\frac{\partial\phi_c}{\partial\bm{q}}\right)^{\!\top},
\label{eq:position-vjp}\\
\left(\frac{\partial\phi_c}{\partial\bm{q}}\right)^{\!\top}
&=\Biggl[\frac{\partial}{\partial\bm{q}}\phi_c\bigl(
\underbrace{\vphantom{\left(\frac{\partial\bm{\xi}_c}{\partial\bm{q}}\right)^{\!\top}}
J_c\lambda,J_c\bm{v},J_c\dot{\bm{v}}^{*},\bm{r}_c}_{\text{\strut gather}}
\bigr)\Biggr]^{\!\top}
=\left(\frac{\partial\bm{\xi}_c}{\partial\bm{q}}\right)^{\!\top}
\underbrace{\vphantom{\left(\frac{\partial\bm{\xi}_c}{\partial\bm{q}}\right)^{\!\top}}
\bigl[\nabla s_c(\bm{y}_c)\,;\,B_c\adj{\bm{y}}_c\,;\,\adj{\bm{y}}_c\,;\,\adj{\bm{r}}_c\bigr]}_{\text{\strut dif\mbox{f}}}
=\underbrace{\left(\frac{\partial\bm{\xi}_c}{\partial\bm{q}}\right)^{\!\top}\adj{\bm{\xi}}_c}_{\text{\strut scatter}}.
\label{eq:position-constraint-vjp}
\end{align}

For the inertial and bias terms in Equation~\ref{eq:position-vjp}, we differentiate $\phi_d=\lambda^{\top}(M\dot{\bm{v}}^{*}+\bm{c})$ in the single RNE reverse pass described in Appendix~\ref{sec:rne-q-derivative}, which avoids differentiating through the CRB assembly of $M(\bm{q})$ or explicitly forming $\partial M/\partial\bm{q}$.
We compute $(\partial\bm{\tau}/\partial\bm{q})^{\top}\lambda$ using local VJPs for passive spring and actuation forces and kinematic VJPs for externally applied body forces and torques.
For brevity, we omit the \texttt{gather}--\texttt{diff}--\texttt{scatter} derivation of the applied force VJP, as we proceed in Section~\ref{sec:vjp-control} to derive the control cotangent using the same approach.

\clearpage
\subsection{Control}
\label{sec:vjp-control}

The applied force $\bm{\tau}$ in Equation~\ref{eq:vjp-residual} depends on the control $\bm{u}$ only through the actuation force $\bm{\tau}_{\mathrm{act}}$.
Consider a joint actuator $i$ with scalar force output $p_i$, gain $a_i$, affine bias coefficients $b_{0i},b_{1i},b_{2i}$, and no activation dynamics.
The actuator has transmission length $L_i(\bm{q})$, moment arm $\nabla L_i$, and transmission velocity $\dot{L}_i=(\nabla L_i)^{\top}\bm{v}$.
We can consider an affine gain $a_i=a_{0i}+a_{1i}L_i+a_{2i}\dot{L}_i$, where fixed gain corresponds to $a_{1i}=a_{2i}=0$.
In either case, $a_i$ is independent of $\bm{u}$ at fixed $\bm{q}$ and $\bm{v}$.
With control and force limits inactive, actuator $i$ produces $p_i=a_i u_i+b_{0i}+b_{1i}L_i+b_{2i}\dot{L}_i$.
The generalized actuation force and its control derivative are :
\begin{equation}
\bm{\tau}_{\mathrm{act}}=\sum_i\nabla L_i\,p_i,
\qquad
\frac{\partial\bm{\tau}_{\mathrm{act}}}{\partial u_i}=a_i\nabla L_i.
\label{eq:actuation-force}
\end{equation}
For example, a standard proportional--derivative (PD) controller with gains $k_p$ and $k_d$ corresponds to $a_i=k_p$ and $(b_{0i},b_{1i},b_{2i})=(0,-k_p,-k_d)$, giving $p_i=k_p(u_i-L_i)-k_d\dot{L}_i$.
If the control or actuator force is clipped, $p_i$ is locally constant in $u_i$, so $\partial\bm{\tau}_{\mathrm{act}}/\partial u_i=\bm{0}$.

The \texttt{gather} stage provides $\bm{\xi}_i=(\lambda^{\top}\nabla L_i,L_i,\dot{L}_i,u_i)$ for the scalar contraction $\phi_i(\bm{\xi}_i)=(\lambda^{\top}\nabla L_i)p_i$.
The \texttt{diff} stage computes $\partial\phi_i/\partial u_i=a_i(\lambda^{\top}\nabla L_i)$, and the \texttt{scatter} stage adds this scalar to entry $i$ of $\adj{\bm{u}}_{\lambda}$.
Let $\bm{e}_i$ denote the $i$th coordinate vector. Substituting Equation~\ref{eq:actuation-force} into Equation~\ref{eq:vjp-residual} and applying Equation~\ref{eq:vjp-scatter-diff} to each actuator gives :
\begin{align}
\adj{\bm{u}}_{\lambda}
&=\left(\frac{\partial\bm{\tau}_{\mathrm{act}}}{\partial\bm{u}}\right)^{\!\top}\lambda
=\sum_i\bm{e}_i\,a_i(\lambda^{\top}\nabla L_i),
\label{eq:control-vjp}\\
\left(\frac{\partial\phi_i}{\partial\bm{u}}\right)^{\!\top}
&=\Biggl[\frac{\partial}{\partial\bm{u}}\phi_i\bigl(
\underbrace{\lambda^{\top}\nabla L_i,L_i,\dot{L}_i,u_i}_{\text{\strut gather}}
\bigr)\Biggr]^{\!\top}
=\bm{e}_i\underbrace{a_i(\lambda^{\top}\nabla L_i)}_{\text{\strut dif\mbox{f}}}
=\underbrace{\bm{e}_i\,a_i(\lambda^{\top}\nabla L_i)}_{\text{\strut scatter}}.
\label{eq:control-vjp-scatter}
\end{align}
For a stateful actuator with a first-order filter $\dot{w}_i=(u_i-w_i)/t_i$ and time constant $t_i$, the activation $w_i$ replaces $u_i$ in the expression for $p_i$, and the backward pass differentiates the discrete-time activation update with respect to $w_i$ and $u_i$.

\subsection{Model parameters}
\label{sec:vjp-parameters}

All marked model parameters share the same $\lambda$ in Equation~\ref{eq:vjp-residual}.
For a degree of freedom $i$, let's consider the joint armature $\alpha_i$ added to $M_{ii}$ and the joint damping coefficient $\delta_i$, which contributes the passive force $-\delta_i v_i$ to $\tau_i$.
For $\bm{\theta}_i=(\alpha_i,\delta_i)^{\top}$, \texttt{gather} assembles $\bm{\xi}_i=(\lambda_i,\dot{v}_i^{*},v_i,\bm{\theta}_i)$ for the scalar contraction $\phi_i$.
Applying Equation~\ref{eq:vjp-scatter-diff}, \texttt{diff} can compute the partial derivatives using autodiff and \texttt{scatter} accumulates the parameter cotangents $\adj{\bm{\theta}}_{i,\lambda}$ :
\begin{align}
\phi_i(\bm{\xi}_i)
&=\lambda_i(\alpha_i\dot{v}_i^{*}+\delta_i v_i),
\qquad
\frac{\partial\phi_i}{\partial\alpha_i}=\lambda_i\dot{v}_i^{*},
\qquad
\frac{\partial\phi_i}{\partial\delta_i}=\lambda_i v_i,
\label{eq:local-parameter-vjp}\\
\adj{\bm{\theta}}_{i,\lambda}
&=-\Biggl[\frac{\partial}{\partial\bm{\theta}_i}\phi_i\bigl(
\underbrace{\vphantom{\left(\frac{\partial\phi_i}{\partial\bm{\theta}_i}\right)^{\!\top}}\lambda_i,\dot{v}_i^{*},v_i,\bm{\theta}_i}_{\text{\strut gather}}
\bigr)\Biggr]^{\!\top}
=-\underbrace{\left(\frac{\partial\phi_i}{\partial\bm{\theta}_i}\right)^{\!\top}}_{\text{\strut dif\mbox{f}}}
=\underbrace{-\lambda_i\begin{bmatrix}\dot{v}_i^{*}\\v_i\end{bmatrix}}_{\text{\strut scatter}}.
\label{eq:parameter-vjp-scatter}
\end{align}
For per-world model parameters, we accumulate cotangents over time steps, while for shared parameters we also sum across parallel worlds.
We differentiate the scalar contraction $\phi_c$ from Section~\ref{sec:vjp-position} with respect to joint friction loss, contact friction coefficients, and constraint solver parameters.
The RNE reverse pass provides cotangents for each body's mass, principal moments of inertia, and inertial frame.

\clearpage
\subsection{Implicit time integration}
\label{sec:implicit-integration}

The \texttt{\{implicit, implicitfast\}} integrators use implicit time integration, as does the \texttt{Euler} integrator with implicit joint damping on (\texttt{eulerdamp} flag).
In these cases, we must differentiate the implicit velocity update to compute the right-hand side $\adj{\dot{\bm{v}}}^{*}$ when solving for $\lambda$ (Equation~\ref{eq:ift-reverse}).
In the forward pass, the constraint solver computes $\dot{\bm{v}}^{*}$ and then the integrator solves a separate linear system for the acceleration $\dot{\bm{v}}_{\mathcal{I}}$ used in the implicit velocity update (Equation~\ref{eq:implicit}) :
\begin{equation}
\bm{v}_{t+h}=\bm{v}_t+h\underbrace{\widehat M^{-1}M\dot{\bm{v}}^{*}}_{\dot{\bm{v}}_{\mathcal{I}}},
\qquad
\widehat M\dot{\bm{v}}_{\mathcal{I}}=M\dot{\bm{v}}^{*}.
\label{eq:integration-solve}
\end{equation}
For the backward pass, we can use autodiff on the position and velocity updates to obtain $\adj{\dot{\bm{v}}}_{\mathcal{I}}$.
From the next-state cotangent $\adj{\bm{z}}=(\adj{\bm{q}}_{t+h},\adj{\bm{v}}_{t+h})$, reverse-mode differentiation computes :
\begin{equation}
\left(\frac{\partial\bm{z}}{\partial(\bm{q}_t,\bm{v}_t,\dot{\bm{v}}_{\mathcal{I}})}\right)^{\!\top}\adj{\bm{z}}
=\Biggl[
\underbrace{\left(\frac{\partial\bm{q}_{t+h}}{\partial\bm{q}_t}\right)^{\!\top}\adj{\bm{q}}_{t+h}}_{\adj{\bm{q}}_{\bm{z}}}
\,;\,
\underbrace{\left(\frac{\partial\bm{q}_{t+h}}{\partial\bm{v}_t}\right)^{\!\top}\adj{\bm{q}}_{t+h}
+\adj{\bm{v}}_{t+h}}_{\adj{\bm{v}}_{\bm{z}}}
\,;\,
\adj{\dot{\bm{v}}}_{\mathcal{I}}
\Biggr],
\label{eq:integration-update-vjps}
\end{equation}
which follows from the multivariable chain rule with $\partial\bm{v}_{t+h}/\partial\bm{q}_t=0$ and $\partial\bm{v}_{t+h}/\partial\bm{v}_t=I$ at fixed $\dot{\bm{v}}_{\mathcal{I}}$.
To compute $\adj{\dot{\bm{v}}}^{*}$, we differentiate $\dot{\bm{v}}_{\mathcal{I}}$ with respect to $\dot{\bm{v}}^{*}$ :
\begin{equation}
\adj{\dot{\bm{v}}}^{*}
=\left(\frac{\partial\dot{\bm{v}}_{\mathcal{I}}}{\partial\dot{\bm{v}}^{*}}\right)^{\!\top}
\adj{\dot{\bm{v}}}_{\mathcal{I}}
=\left(\widehat M^{-1}M\right)^{\!\top}\adj{\dot{\bm{v}}}_{\mathcal{I}}
=M^{\top}\underbrace{(\widehat M^{\top})^{-1}\adj{\dot{\bm{v}}}_{\mathcal{I}}}_{\lambda_{\mathcal{I}}}.
\label{eq:integration-multiplier}
\end{equation}
Thus, we can compute the integration multiplier $\lambda_{\mathcal{I}}$ with one additional linear solve of $\widehat M^{\top}\lambda_{\mathcal{I}}=\adj{\dot{\bm{v}}}_{\mathcal{I}}$, before solving $H\lambda=M^{\top}\lambda_{\mathcal{I}}$ for the backward multiplier $\lambda$.
For the step-input cotangents in Equation~\ref{eq:step-ift-adjoint}, the first term through $\mathcal{I}$ includes both the state updates and implicit solve :
\begin{align}
\adj{\bm{\theta}}
&=\left(\frac{\partial\mathcal{I}}{\partial\bm{\theta}}\right)^{\!\top}\adj{\bm{z}}
+\adj{\bm{\theta}}_{\lambda}
\label{eq:integration-step-chain}\\
&=\underbrace{\adj{\bm{\theta}}_{\bm{z}}+\adj{\bm{\theta}}_{\lambda_{\mathcal{I}}}}_{\text{through }\mathcal{I}}
+\underbrace{\vphantom{\adj{\bm{\theta}}_{\lambda_{\mathcal{I}}}}\adj{\bm{\theta}}_{\lambda}\mathrlap{.}}_{\text{through }\dot{\bm{v}}^{*}}
\label{eq:integration-split}
\end{align}
For $\bm{\theta}=(\bm{q}_t,\bm{v}_t,\bm{u}_t,\Theta)$, the state updates contribute $\adj{\bm{\theta}}_{\bm{z}}=[\adj{\bm{q}}_{\bm{z}}\,;\,\adj{\bm{v}}_{\bm{z}}\,;\,\bm{0}\,;\,\bm{0}]$ since neither update depends explicitly on $\bm{u}_t$ or $\Theta$.
Propagating $\adj{\dot{\bm{v}}}_{\mathcal{I}}$ through the implicit solve at fixed $\dot{\bm{v}}^{*}$ gives $\adj{\bm{\theta}}_{\lambda_{\mathcal{I}}}=(\partial\dot{\bm{v}}_{\mathcal{I}}/\partial\bm{\theta})^{\!\top}\adj{\dot{\bm{v}}}_{\mathcal{I}}$.
Holding $\dot{\bm{v}}^{*}$, $\dot{\bm{v}}_{\mathcal{I}}$, and $\lambda_{\mathcal{I}}$ fixed, we evaluate this VJP by differentiating the residual $\widehat M\dot{\bm{v}}_{\mathcal{I}}-M\dot{\bm{v}}^{*}$ of the linear system in Equation~\ref{eq:integration-solve}, contracted with $\lambda_{\mathcal{I}}$ :
\begin{equation}
\adj{\bm{\theta}}_{\lambda_{\mathcal{I}}}
=-\left[\frac{\partial}{\partial\bm{\theta}}
\lambda_{\mathcal{I}}^{\top}\left(\widehat M\dot{\bm{v}}_{\mathcal{I}}-M\dot{\bm{v}}^{*}\right)\right]^{\!\top},
\label{eq:integration-residual}
\end{equation}
where the negative sign arises when solving for $\partial\dot{\bm{v}}_{\mathcal{I}}/\partial\bm{\theta}$ by implicit differentiation, as in the derivation of $\adj{\bm{\theta}}_{\lambda}$.
Substituting $\widehat M=M-hD_{\mathcal{I}}$ gives :
\begin{equation}
\widehat M\dot{\bm{v}}_{\mathcal{I}}-M\dot{\bm{v}}^{*}
=(M-hD_{\mathcal{I}})\dot{\bm{v}}_{\mathcal{I}}-M\dot{\bm{v}}^{*}
=-M\underbrace{(\dot{\bm{v}}^{*}-\dot{\bm{v}}_{\mathcal{I}})}_{\bm{w}}
-hD_{\mathcal{I}}\dot{\bm{v}}_{\mathcal{I}}.
\label{eq:integration-residual-expansion}
\end{equation}
We can evaluate the local scalar contractions for $\adj{\bm{\theta}}_{\lambda}$ and $\adj{\bm{\theta}}_{\lambda_{\mathcal{I}}}$ together using the same \texttt{gather}--\texttt{diff}--\texttt{scatter} approach.
For example, we differentiate the combined contraction $\lambda^{\top}(M\dot{\bm{v}}^{*}+\bm{c})-\lambda_{\mathcal{I}}^{\top}M\bm{w}$ for the inertia and bias forces in a single RNE reverse pass, without explicitly forming $\partial M/\partial\bm{\theta}$.

\clearpage
\section{Extended Experiments}

\subsection{Task definitions}
\label{sec:task-definitions}

Table~\ref{tab:task-settings} summarizes the experimental settings.
Each world has its own optimization variables.
Trajectories span $T$ physics steps indexed by $t$, with physics time step $h$ and control interval $h_u$.
The task suite covers \{\texttt{Euler}, \texttt{implicitfast}\} integrators and \{\texttt{elliptic}, \texttt{pyramidal}\} friction cones.
For raw task score $S_k$, we report progress as $S_{\mathrm{progress}}=(S_k-S_0)/(1-S_0)$, so $S_{\mathrm{progress}}=0$ at initialization and $S_{\mathrm{progress}}=1$ when the task goal is reached.

\begin{table}[H]
\centering
\small
\setlength{\tabcolsep}{4pt}
\renewcommand{\arraystretch}{1.05}
\begin{tabular}{@{}lrrrrrrr@{}}
\toprule
Task & Worlds & $h$ (ms) & $h_u$ (ms) & Trajectory $T$ & Window $B$ & Iterations & Learning rate \\
\midrule
Bounce & 4 & 5 & n/a & 200 & $T$ & 100 & 0.001 \\
Cradle & 64 & 0.5 & n/a & 2400 & $T$ & 100 & 0.05 \\
Slide & 64 & 4 & n/a & 150 & $T$ & 100 & 0.1 \\
Dominos & 64 & 5 & n/a & 500 & $T$ & 100 & 0.015 \\
\midrule
Cartpole & 4 & 10 & 10 & 200 & $T$ & 200 & 0.02 \\
Ant & 64 & 10 & 10 & 360 & 50 & 200 & 0.005 \\
Cheetah & 64 & 10 & 10 & 100 & $T$ & 200 & 0.01 \\
Reacher & 64 & 20 & 20 & 120 & $T$ & 100 & 0.002 \\
\midrule
Go1 Jump & 4 & 5 & 10 & 400 & $T$ & 160 & 0.01 \\
Go1 Gallop & 64 & 5 & 10 & 300 & $T$ & 160 & 0.03 \\
Go1 Handstand & 64 & 5 & 10 & 200 & $T$ & 160 & 0.03 \\
Go1 Spin & 64 & 5 & 10 & 600 & 200 & 160 & 0.003 \\
\midrule
Incline Friction & 4 & 4 & n/a & 100 & $T$ & 60 & 0.02 \\
Go1 Joint Friction & 64 & 5 & 5 & 500 & 100 & 400 & 0.03 \\
G1 Armature & 64 & 5 & 20 & 200 & 40 & 400 & 0.03 \\
Franka Inertia & 64 & 5 & 5 & 600 & 200 & 400 & 0.05 \\
\bottomrule
\end{tabular}
\caption{\textbf{Hyperparameters for simulation and optimization.}
Trajectory length $T$ and backpropagation window $B$ are measured in physics steps.
Backpropagation spans the entire trajectory when $B=T$ and is truncated between windows when $B<T$.
}
\label{tab:task-settings}
\end{table}

\subsubsection{Initial value problems}

\noindent\textbf{Bounce.}
We optimize a ball's initial linear velocity $\bm v_0^{\mathrm{lin}}$ to reach a target after floor and wall collisions.
The loss is $L=\|\bm p_T-\bm p^*\|^2$, where $\bm p_T$ is the ball's final position and $\bm p^*$ is the target position.

\noindent\textbf{Cradle.}
We optimize the rightmost (blue) pendulum's initial angular velocity $\dot\theta_0$ to transfer energy to the leftmost (red) pendulum in a five-ball Newton's cradle.
To maximize the leftmost ball's final energy, the loss is $L=-(gz_T+\tfrac12 v_T^2)$, where $z_T$ is its final vertical displacement, $v_T$ is its final linear speed, and $g$ is gravitational acceleration.

\noindent\textbf{Slide.}
We optimize the initial planar velocities $\bm v_{i,0}$ of a box, cylinder, and sphere so they slide under friction and stop at their respective targets.
The loss is $L=\sum_{i=1}^3(\|\bm p_{i,T}-\bm p_i^*\|^2+0.1\|\bm v_{i,T}\|^2)$, where $\bm p_{i,T}$ and $\bm v_{i,T}$ are final planar positions and velocities, and $\bm p_i^*$ are target positions.

\noindent\textbf{Dominos.}
We optimize the magnitude $F_0$ of an initial force applied to the first domino, to topple the domino chain as quickly as possible.
The loss is $L=\sum_{t=1}^T t(H_t-0.1\cos\theta_t)$, where $\theta_t$ is the angle between the push direction and the first domino's vertical axis.
The height term is $H_t=\frac1N\sum_{i=1}^N(z_{i,t}/z_{i,0})^2$ over $N$ dominos, where $z_{i,t}$ is the height of domino $i$'s center and $z_{i,0}$ its initial upright value.

\subsubsection{Trajectory optimization: DMC Suite}

We optimize normalized joint torque commands for Ant, Cheetah, and Reacher, and normalized cart force commands for Cartpole, all constrained to $[-1,1]$.
For trajectory optimization, we minimize the expected loss per time step, $L=\frac1T\sum_{t=1}^T L_t$.

\noindent\textbf{Cartpole.}
The loss term is $L_t=\theta_t^2+\frac{t}{T}(0.1\dot\theta_t^2+0.2x_t^2+0.2\dot x_t^2)$, where $x_t$ is cart position and $\theta_t$ is the pole's angular error from upright.

\noindent\textbf{Ant.}
The loss term is $L_t=-2v_{x,t}+\mathcal P_t$, where $v_{x,t}$ is base forward velocity.
The penalty term $\mathcal P_t$ covers lateral, vertical, and angular velocity, height, orientation, $1$ Hz gait tracking, and control magnitude.

\noindent\textbf{Cheetah.}
The loss term is $L_t=-\dot x_t-2z_t+4(1-\cos\theta_t)+0.1\dot\theta_t^2$, where $x_t,z_t,\theta_t$ are the torso's forward displacement, vertical displacement, and pitch angle.

\noindent\textbf{Reacher.}
The loss term is $L_T=\|\bm p_T-\bm p^*\|^2+\|\bm v_T\|^2$, where $\bm p_T$ is final planar fingertip position, $\bm p^*$ is the target, and $\bm v_T$ is final joint velocity.
Only the final step contributes, so $L=L_T$.

\subsubsection{Trajectory optimization: Quadruped}

We optimize 12D relative joint-position actions $\bm u_t$, with PD targets $\bm q_t^{\mathrm{target}}=\bm q^{\mathrm{home}}+\bm u_t$ and fixed gains.
Trajectories with a Go1 quadruped start from a settled pose.
We minimize the expected loss per time step, $L=\frac1T\sum_{t=1}^T L_t$.
Each loss $L_t$ includes the action penalty $\mathcal P_{u,t}=0.002\|\bm u_t\|^2$.

\noindent\textbf{Jump.}
The loss term is $L_t=100w_t^{\rm T}(\dot z_t-1.5)^2+w_t^{\rm L}(200\|\bm q_t-\bm q^0\|^2+20\|\bm v_t\|^2)+\mathcal P_{u,t}$, where $z_t$ is base height and $\bm q^0$ is the settled initial pose.
The takeoff weight $w_t^{\rm T}$ is one between $0.4$s and $0.5$s and zero otherwise, while the landing weight $w_t^{\rm L}$ ramps from zero to one between $1.2$s and $1.4$s.

\noindent\textbf{Gallop.}
The loss term is $L_t=(v_t^{\rm fwd}-v_t^*)^2+(z_t-0.30)^2+\mathcal P_t+\mathcal P_{u,t}$, where $v_t^{\rm fwd}$ is body-frame forward velocity and $z_t$ is base height.
The desired speed $v_t^*$ ramps to $1.2$ m/s over the first $30\%$ of the trajectory.
The term $\mathcal P_t$ combines penalties for lateral velocity, body rotation, tracking a $3.5$ Hz foot-height pattern, foot slip, and Raibert foot placement.

\noindent\textbf{Handstand.}
The loss term is $L_t=\frac{t}{T}[2(1-(Q_t^{\top}Q^*)^2)+\mathcal P_t]+\mathcal P_{u,t}$, where $Q_t$ is the base quaternion and $Q^*$ is the $90^\circ$ pitch target.
The term $\mathcal P_t$ penalizes angular velocity and head clearance of less than $0.25$ m from the ground.

\noindent\textbf{Spin.}
The loss term is $L_t=(\omega_{z,t}-4.5)^2+\mathcal P_t+\mathcal P_{u,t}$, where $\omega_{z,t}$ is the base's angular velocity about the vertical $z$-axis and $4.5$ rad/s is the target spin rate.
The term $\mathcal P_t$ combines penalties for base drift, tilt, height and posture errors, foot placement errors, and action deltas.

\subsubsection{System identification}

We fit physical model parameters to match target motion.
For Go1, G1, and Franka, the loss $L=\sum_t\|\bm q_t^j-\bm q_t^{j,*}\|^2$ compares simulated and reference joint angles at the reference sampling times, with controls and PD gains fixed.
We fit parameters on the first $T$ steps, and then continue to evaluate on another $T$ steps.

\noindent\textbf{Incline Friction.}
We optimize sliding friction $\mu$ to keep a block stationary on a $25^\circ$ incline.
The loss is $L=(x_T-x_0)^2$, where $x_t$ is the block's downslope position.

\noindent\textbf{Go1 Joint Friction.}
We optimize joint \texttt{frictionloss} and \texttt{damping} coefficients $\{\eta_i,\delta_i\}_{i=1}^{12}$ under five-harmonic chirp excitation, with reference values $\eta_i^*=0.2$ and $\delta_i^*=2.0$.

\noindent\textbf{G1 Armature.}
We optimize armature scale $a$, with $\bm\alpha=a\bm\alpha^*$ for reference armatures $\bm\alpha^*$.
The loss compares 29D joint trajectories with the recorded \texttt{shuffle\_dance} motion at frame boundaries.

\noindent\textbf{Franka Inertia.}
We optimize six log scales $\{\ell_i\}_{i=1}^6$ for links 1 through 6, scaling reference masses and principal inertias as $(m_i,I_i)=\exp(\ell_i)(m_i^*,I_i^*)$.
The reference joint trajectories use chirp excitation with gravity compensation.

\subsection{Trajectory optimization: DMC Suite}
\label{sec:dmsuite}

\begin{figure}[H]
  \centering
  \includegraphics[width=\linewidth]{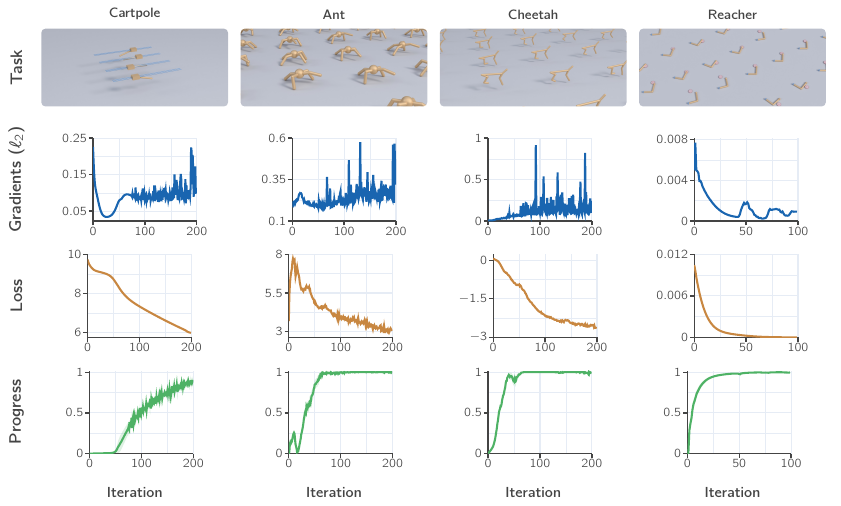}
  \caption{\textbf{Results for trajectory optimization: DMC Suite.} Curves show means over 64 randomized environments (4 for Cartpole). Shading indicates 95\% confidence intervals for progress.}
  \label{fig:dmsuite}
\end{figure}

\end{document}